\documentclass[letterpaper]{article} 
\usepackage[preprint]{aaai2027}  
\copyrighttext{Accepted at the 41st AAAI Conference on Artificial Intelligence (AAAI-27). This extended version includes the technical appendix.}
\usepackage[hyphens]{url}  
\usepackage{graphicx} 
\usepackage{natbib}  
\usepackage{caption} 
\usepackage{algorithm}
\usepackage{algorithmic}
\usepackage{IEEEtrantools}
\usepackage{amsmath,amssymb,amsfonts,amsthm}
\usepackage{bm}
\usepackage{booktabs}
\usepackage{subcaption}
\usepackage{multirow}
\usepackage{placeins}
\theoremstyle{plain}
\newtheorem{theorem}{Theorem}
\newtheorem{lemma}{Lemma}

\newtheorem{corollary}{Corollary}
\theoremstyle{definition}
\newtheorem{definition}{Definition}

\newtheorem{assumption}{Assumption}
\newcommand{\R}{\mathbb{R}}
\newcommand{\E}{\mathbb{E}}
\newcommand{\Gauss}{\mathcal{N}}
\newcommand{\Norm}[1]{\lVert #1 \rVert}
\newcommand{\eps}{\epsilon}
\DeclareMathOperator{\sens}{sens}
\newcommand{\tn}[1]{\textnormal{#1}}
\newcommand{\Reals}{\mathbb{R}}
\newcommand{\set}[1]{\mathcal{#1}}
\newcommand{\mat}[1]{\bm{#1}}
\newcommand{\vect}[1]{\bm{#1}}
\newcommand{\trans}[1]{#1^{\top}}
\newcommand{\inv}[1]{#1^{-1}}
\newcommand{\diag}[1]{\operatorname{diag}\left(#1\right)}
\newcommand{\eqdef}{\triangleq}
\newcommand{\ope}{\mathop{}\!\operatorname{e}}
\newcommand{\Bmat}{\mat{B}}
\newcommand{\mA}{\mat{A}}
\newcommand{\mC}{\mat{C}}
\newcommand{\mH}{\mat{H}}
\newcommand{\mZ}{\mat{Z}}
\newcommand{\mI}{\mat{I}}
\newcommand{\vg}{\vect{g}}
\newcommand{\vbias}{\vect{b}}
\newcommand{\vz}{\vect{z}}
\newcommand{\vth}{\vect{\theta}}

\theoremstyle{plain}
\newtheorem{athm}{Theorem}[section]
\newtheorem{alemma}[athm]{Lemma}
\newtheorem{aprop}[athm]{Proposition}
\newtheorem{acor}[athm]{Corollary}
\theoremstyle{definition}
\newtheorem{aassumption}{Assumption}[section]
\newtheorem{aremark}{Remark}[section]

\title{Differentially Private Learning with \\ Correlated-Noise Mechanisms and Dynamic Clipping}
\author{
    Mohammed Ayalew Belay\textsuperscript{\rm 1},
    Brian Estadimas Arfeto\textsuperscript{\rm 1,\dag},
    Hsuan-Yin Lin\textsuperscript{\rm 1},
    Eirik Rosnes\textsuperscript{\rm 1}
}
\affiliations{
    \textsuperscript{\rm 1}Simula UiB, Bergen, Norway\\
    \textsuperscript{\dag}Department of Informatics, University of Bergen, Bergen, Norway\\
    \{ayalew, brian, lin, eirikrosnes\}@simula.no
}

\begin{document}

\maketitle

\begin{abstract}
Differentially private model training faces utility degradation due to gradient clipping and noise injection. Two complementary remedies have largely been studied in isolation. The first uses temporally correlated noise, typically through matrix-factorization mechanisms, so that noise can partially cancel across training steps. The second employs dynamic clipping, adapting the clipping threshold over the course of training. However, matrix-factorization mechanisms generally assume fixed sensitivity, whereas dynamic-clipping methods typically rely on independent noise at each step.
In this paper, we introduce Dynamic-Clipping Matrix Factorization (DCMF), a novel framework that unifies these two methods. Our key observation is that, once per-example gradients are normalized to unit sensitivity, any public clipping schedule acts as a diagonal transformation of the optimization workload; a fixed correlated-noise mechanism can therefore be combined with a time-varying schedule at no additional privacy cost. DCMF recovers DP-SGD, matrix-factorization mechanisms, and dynamic-clipping DP-SGD as special cases. We provide convex and nonconvex convergence guarantees and an empirical evaluation using five benchmark datasets.
DCMF methods consistently outperform DP-SGD and related baselines in the high-privacy regime ($\epsilon = 2$), while remaining competitive at lower privacy levels ($\epsilon = 12$).
\end{abstract}

\section{Introduction}
\label{sec:intro}

Differentially private stochastic gradient descent (DP-SGD) has become a standard approach for training machine learning models on sensitive data with formal privacy guarantees~\cite{song2013stochastic,bassily2014private,abadi2016deep}. DP-SGD protects individual training records from leakage attacks by clipping per-example gradients and adding Gaussian noise calibrated through a privacy accountant~\cite{dwork2006calibrating,dwork2014algorithmic,mironov2017renyi,dong2022gaussian,gopi2021numerical}. Despite its broad adoption, it often incurs a substantial utility reduction compared with non-private training, especially at strong privacy levels where the injected noise can overwhelm the true gradient signal and clipping can introduce significant bias into the gradient estimates~\cite{de2022unlocking,li2022large}.

To mitigate this utility loss, two largely independent research directions have emerged. The first exploits the temporal structure of the injected noise~\cite{pillutla2025correlated,choquettechoo2024correlated}. Instead of using independent noise at each optimization step, temporally correlated noise generated through matrix factorization enables accumulated noise to partially cancel over time, leading to more accurate optimization trajectories and improved model utility~\cite{kairouz2021practical,denisov2022improved,choquettechoo2023multiepoch,choquettechoo2023banded,fichtenberger2023constant}. The second direction addresses the nonstationary nature of optimization by dynamically adapting the clipping threshold and noise scale throughout training~\cite{andrew2021differentially}. Compared with the static clipping threshold used in standard DP-SGD, these methods reduce clipping bias during the early stages of training while avoiding unnecessary noise as gradients become smaller later in the optimization~\cite{bu2023automatic,du2021dynamic}.

\begin{figure}[t]
\centering
\includegraphics[width=0.8\columnwidth]{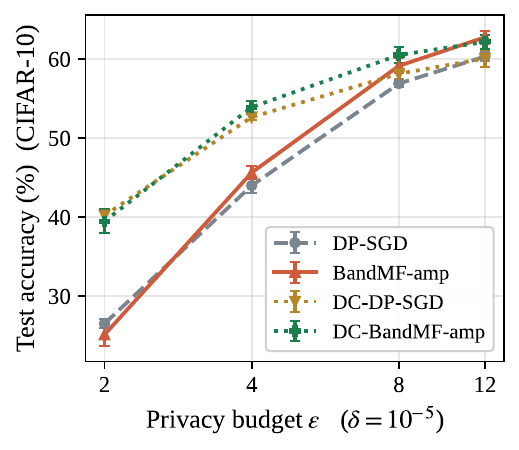}
\caption{Privacy--utility trade-off on CIFAR-10.}
\label{fig:intro}
\end{figure}

Existing dynamic DP-SGD methods assume independent per-step noise, while correlated-noise mechanisms rely on a static clipping sensitivity. This raises the question: \emph{Can dynamic clipping and temporally correlated noise be unified in a single private optimization framework?} We answer it with \emph{Dynamic-Clipping Matrix Factorization} (DCMF). Our key observation is that, once each per-example gradient is normalized to unit sensitivity, dynamic clipping is a diagonal transformation of the private workload: we retain a fixed correlated-noise mechanism and scale both the clipped updates and the noise by a public, time-varying schedule, \emph{without additional privacy cost}. Our contributions are as follows:
\begin{itemize}
\item We introduce a matrix-mechanism framework that combines dynamic clipping schedules and temporally correlated noise into a single dynamic workload factorization, and prove that it inherits exactly the privacy guarantee of its constant-clip counterpart (Theorem~\ref{thm:privacy}).

\item We analyze how clipping and correlation interact for the deployed, per-example-clipped algorithm, with high-probability convergence guarantees for convex (Theorem~\ref{thm:hp-convergence}) and nonconvex (App.~D) objectives, showing that a geometrically decaying clipping schedule can outperform a static one (Corollary~\ref{cor:hp-geometric-improvement}) and that combining both ingredients is strictly better than either alone in the high-privacy regime (App.~C).

\item We evaluate two instantiations of DCMF built on banded matrix factorization (BandMF)~\cite{choquettechoo2023banded}: DC-BandMF, under cyclic participation, and DC-BandMF-amp, which adds amplification by block-cyclic Poisson sampling. On five datasets, including a ResNet-18 on EuroSAT, they show consistent gains in the high-privacy regime over DP-SGD, BandMF, and dynamic-clipping DP-SGD, and over a matched learning-rate-decay control.
\end{itemize}

\section{Related Work and Background}
\label{sec:related}

\subsection{Differentially Private Learning}
\label{sec:bg-dpsgd}

Differential privacy (DP) bounds the influence that any single record can have on the output of a randomized mechanism~\cite{dwork2014algorithmic}. We adopt \emph{zero-out} adjacency, the standard convention for multi-participation accounting~\cite{kairouz2021practical,choquettechoo2023multiepoch,pillutla2025correlated}: two datasets $\set{D}$ and $\set{D}'$ are \emph{adjacent}, written $\set{D} \simeq \set{D}'$, if $\set{D}'$ is obtained from $\set{D}$ by replacing one example with a null example of identically zero gradient (or vice versa). All methods, baselines included, are calibrated under this convention; replace-one adjacency would scale every sensitivity by at most two for all methods alike, changing no comparison.

\begin{definition}[$(\epsilon,\delta)$-DP~\cite{dwork2006calibrating, dwork2006our}]
\label{def:dp}
For $\epsilon > 0$ and $\delta \in [0,1)$, a mechanism $M$ with output space $\set{Y}$ satisfies $(\epsilon,\delta)$-DP if $\Pr[M(\set{D}) \in \set{S}] \le \ope^{\epsilon} \Pr[M(\set{D}') \in \set{S}] + \delta$ for all measurable sets $\set{S} \subseteq \set{Y}$ and all adjacent datasets $\set{D} \simeq \set{D}'$.
\end{definition}

\begin{definition}[$\mu$-GDP and Gaussian mechanism~\cite{pillutla2025correlated, dong2022gaussian}]
\label{def:gdp}
A mechanism $M$ is \emph{$\mu$-Gaussian differentially private} ($\mu$-GDP) if, for any adjacent datasets $\set{D}\simeq \set{D}'$, there exists a (possibly randomized) map $g : \Reals \to \set{Y}$ such that $g(Z) \stackrel{d}{=} M(\set{D})$ and $g(Z') \stackrel{d}{=} M(\set{D}')$, where $Z \sim \Gauss(0,1)$, $Z' \sim \Gauss(\mu,1)$, $\Gauss(a,s^2)$ denotes the Gaussian distribution with mean $a$ and variance $s^2$, and $\stackrel{d}{=}$ denotes equality in distribution. If $f$ maps datasets to $\R^m$ with $\ell_2$-sensitivity $\sens(f)\triangleq \max_{\set{D} \simeq \set{D}'} \|f(\set{D}) - f(\set{D}')\|_2$ (Frobenius norm for matrix-valued maps), the \emph{Gaussian mechanism} $M(\set{D}) = f(\set{D}) + \vz$, $\vz \sim \Gauss(\vect{0}, \nu^2 \mat{I}_m)$, $\nu = \sigma \cdot \sens(f)$, is $\tfrac{1}{\sigma}$-GDP.
\end{definition}
A smaller $\mu$ indicates stronger privacy. GDP composes cleanly and converts to $(\epsilon,\delta)$-DP or R{\'e}nyi DP~\cite{mironov2017renyi,gopi2021numerical}; DP is preserved under data-independent post-processing and degrades gracefully under adaptive composition~\cite{dwork2014algorithmic,dong2022gaussian}.

\paragraph{DP-SGD.}
Given a dataset $\set{D} = (x_1, \dots, x_N)$ of $N$ examples (e.g., feature--label pairs) and a loss
$\ell(\vect{\theta}, x)$ with model parameters $\vect{\theta}\in\R^m$, DP-SGD
\cite{song2013stochastic,bassily2014private,abadi2016deep} privatizes the SGD update at step $t$ by (i) clipping the gradient $\vect{v}_t \triangleq \nabla_{\vect{\theta}}\ell(\vect{\theta}_t, x_{i_t})$ of the example $x_{i_t}\in\set{D}$ used at step $t$ to a norm bound $\zeta > 0$,
\begin{IEEEeqnarray}{c}
    \vect{g}_t = \tn{clip}_{\zeta}(\vect{v}_t),\;
    \tn{clip}_{\zeta}(\vect{v}) \triangleq \vect{v} \min\!\Big\{1, \tfrac{\zeta}{\|\vect{v}\|_2}\Big\},\label{eq:clip}
\end{IEEEeqnarray}
which bounds the $\ell_2$-sensitivity of each step, and (ii) adding independent
Gaussian noise before the model update,
\begin{IEEEeqnarray}{c}
    \hat{\vect{g}}_t = \vect{g}_t + \vect{z}_t, \,
    \vect{z}_t \sim \Gauss(\vect{0}, \nu^2 \mat{I}_m),
    \,
    \vect{\theta}_{t+1} = \vect{\theta}_t - \eta\, \hat{\vect{g}}_t,\label{eq:dpsgd}\IEEEeqnarraynumspace
\end{IEEEeqnarray}
where $t\in[0:n-1]$ indexes the training steps, with $[a:b]\triangleq\{a,a+1,\dots,b\}$ for integers $a\le b$, and $\eta > 0$ is the learning rate. In the mini-batch variant, $\vect{g}_t$ is the \emph{sum} of clipped per-example gradients over the batch; its per-example sensitivity is still bounded by $\zeta$, and the averaging by the batch size is public post-processing~\cite{abadi2016deep}. DP-SGD nevertheless loses utility at strong privacy levels because noise accumulates and clipping biases the gradient estimates~\cite{de2022unlocking,li2022large,chen2020understanding,koloskova2023revisiting}.

\subsection{Correlated-Noise Mechanisms}
\label{sec:bg-mf}

\paragraph{Private learning as weighted prefix-sum estimation.}
Unrolling the non-private SGD recursion corresponding to~\eqref{eq:dpsgd} (i.e., with $\vz_t=\vect{0}$) gives $\vect{\theta}_t - \vect{\theta}_0 = -\eta \sum_{\tau < t} \vect{g}_\tau$: The iterates are determined by the \emph{prefix sums} of the gradients. Stacking gradients row-wise into $\mat{G} \eqdef \trans{[\trans{\vect{g}_0}, \ldots, \trans{\vect{g}_{n-1}}]}\in \Reals^{n \times m}$, the full trajectory is the linear map $\mat{S} = \mat{A}_{\text{pre}} \mat{G}$, where $\mat{A}_{\text{pre}} \in \{0,1\}^{n \times n}$ is the lower-triangular all-ones \emph{prefix-sum workload matrix}~\cite{li2015matrix, denisov2022improved}. More generally, first-order optimizers with momentum, weight decay, or learning-rate schedules correspond to other lower-triangular workload matrices $\mat{A}$~\cite{pillutla2025correlated}. Privatizing training thus reduces to privately estimating $\mat{A}\mat{G}$.

\paragraph{The matrix-factorization mechanism.}
Instead of adding independent noise to each row of $\mat{G}$ (which corresponds to privatizing $\mat{G}$ itself and post-processing by $\mat{A}$), the matrix mechanism ($\mathcal{M}$) factorizes the workload as $\mat{A} = \mat{B}_{\tn{base}}\mat{C}$ with a lower-triangular \emph{strategy matrix (encoder)} $\mat{C} \in \Reals^{n \times n}$ and \emph{decoder} $\mat{B}_{\tn{base}} \eqdef \mat{A}\inv{\mat{C}}$, and releases
\begin{equation}
\label{eq:mf-mech}
    \mathcal{M}(\mat{G}) \;=\; \mat{B}_{\tn{base}}\,(\mat{C}\mat{G} + \mat{Z})
    \;=\; \mat{A}\mat{G} + \mat{B}_{\tn{base}}\mat{Z},
\end{equation}
where $\mat{Z} \in \Reals^{n \times m}$ has i.i.d.\ $\Gauss(0, \nu^2)$ entries. The signal $\mat{A}\mat{G}$ is preserved exactly; only the noise term $\mat{B}_{\tn{base}}\mat{Z}$ remains, and it is temporally correlated because $\mat{B}_{\tn{base}}$ mixes the i.i.d.\ noise $\mat{Z}$ across steps~\cite{li2015matrix}. The trivial factorization $\mat{C}=\mat{I}_n$ (so $\mat{B}_{\tn{base}}=\mat{A}$) recovers independent-noise DP-SGD. The privacy cost is governed by the sensitivity of the map $\mat{G}\mapsto\mat{C}\mat{G}$, which we abbreviate $\sens(\mat{C})$.

\paragraph{Encoder matrix constraints.}
Structured strategies trade utility against computation and memory. \emph{Dense} factorizations attain low error but are costly~\cite{choquettechoo2023multiepoch}; \emph{Toeplitz} strategies are near-optimal for prefix sums~\cite{fichtenberger2023constant,henzinger2023almost}; \emph{banded Toeplitz} strategies enable efficient multi-epoch sensitivity and amplification~\cite{choquettechoo2023banded,kalinin2024banded,choquettechoo2024privacy}, which near-exact amplification extends to general nonnegative lower-triangular strategies~\cite{choquettechoo2025nearexact}; and \emph{buffered linear Toeplitz strategies} reduce memory~\cite{dvijotham2024efficient,mcmahan2024hassle}.

\paragraph{Multi-participation mechanisms.}
When training makes multiple passes over the data, changing one example perturbs several rows of $\mat{G}$. A \emph{participation schema} $\Pi$ restricts which sets of steps a single example may occupy: $\mat{G}\overset{\Pi}{\simeq}\mat{G}'$ if they differ only in rows indexed by some pattern $\pi \in \Pi$, with $\|\vect{g}_t - \vect{g}'_t\|_2 \le \zeta$ for $t \in \pi$ (the zero-out convention)~\cite{pillutla2025correlated}. In \emph{cyclic} (or $(k,b)$-block-cyclic) participation an example participates every $b$ steps for at most $k$ epochs~\cite{choquettechoo2023multiepoch}, so $b$ is also the minimum separation between participations; \emph{$b$-min-separation} relaxes this to consecutive participations at least $b$ steps apart; and \emph{block-cyclic Poisson sampling} partitions the data into $b$ blocks and Poisson-subsamples cyclically from one block per step, adding amplification by sampling for banded $\mat{C}$~\cite{choquettechoo2023banded}. With $N$ examples, expected batch size $B$, and $n$ steps, an epoch has $\lfloor N/B\rfloor$ steps and an example participates at most $k = \lceil n/\lfloor N/B\rfloor \rceil{}$ times, so the batch size enters the privacy analysis only through $\Pi$ and the sampling rates. The \emph{participation-calibrated sensitivity} $\sens(\mat{C}, \Pi) \triangleq \max\{\|\mat{C}(\mat{G} - \mat{G}')\|_{\tn{F}}\colon\mat{G} \overset{\Pi}{\simeq}\mat{G}'\}$ admits the following characterization.
\begin{lemma}[Multi-participation sensitivity]
\label{lem:multi-sens}
For any schema $\Pi$ and lower-triangular $\mat{C} \in \Reals^{n \times n}$,
\begin{equation}
    \sens(\mat{C}, \Pi)^2
    \leq\zeta^2 \max_{\pi \in \Pi} \sum_{t, \tau \in \pi}
    \big| (\mat{C}^\top \mat{C})[t, \tau] \big| ,
\end{equation}
with equality (and independence of the model dimension $m$) whenever
$(\mat{C}^\top \mat{C})[t,\tau] \ge 0$ for all $t, \tau \in \pi$ and all
$\pi \in \Pi$.
\end{lemma}
For banded strategies, the maximization over $\Pi$ collapses: bandedness makes distinct participations orthogonal, and the Toeplitz structure pins down the worst-case pattern.
\begin{theorem}[Sensitivity for banded Toeplitz strategies~\cite{pillutla2025correlated}]
\label{thm:banded-sens}
Let $\mat{C}$ be $w$-banded with $w$ $\le b$. Under $b$-min-separation (and hence cyclic) participation with at most $k$ participations,
\begin{equation}
    \sens(\mat{C}, \Pi)^2 =\zeta^2 \max_{\pi \in \Pi} \sum_{t \in \pi} \big\| \mat{C}[:, t] \big\|_2^2
    \le k\,\zeta^2\,\|\mat{C}\|_{\textnormal{col}}^2,
\end{equation}
where $\|\mat{C}\|_{\tn{col}}\eqdef\max_{t}\|\mat{C}[:,t]\|_2$ is the maximum column norm.
\end{theorem}
Theorem~\ref{thm:banded-sens} makes the clipping--correlation coupling explicit: noise calibration scales with $\zeta$ and a column-norm functional of $\mat{C}$. In normalized DCMF (Section~\ref{subsec:normalized-gradients}), sensitivities are evaluated for the matrix $\mat{H}$ of clipped gradients normalized by the threshold (rows $\vect{h}_t=\vect{g}_t/\zeta_t$) under unit per-example sensitivity ($\zeta=1$ in Lemma~\ref{lem:multi-sens} and Theorem~\ref{thm:banded-sens}); the diagonal matrix $\mat{D}_\zeta$ of thresholds carries the public clipping scale, which appears as factors such as $\zeta_0^2$ in the convergence analysis.

\subsection{Dynamic Gradient Clipping in Private Learning}
\label{sec:related:clip}

The clip norm $\zeta$ controls a bias--variance trade-off. Clipping the raw gradient $\vect{v}_t$ in~\eqref{eq:clip} introduces the bias $\vect{v}_t-\tn{clip}_{\zeta}(\vect{v}_t)$ whenever $\|\vect{v}_t\|_2>\zeta$, which can distort descent and prevent convergence to a stationary point~\cite{chen2020understanding,koloskova2023revisiting,zhang2020why,xiao2023theory}, whereas the noise scales linearly with $\zeta$. Because gradient norms typically shrink during training, a static threshold can be suboptimal. Adaptive clipping privately tracks a gradient-norm quantile, spending privacy budget on its release~\cite{andrew2021differentially}; dynamic clipping instead jointly decays $\zeta_t$ and the noise scale along a predetermined, data-independent schedule~\cite{du2021dynamic}. Both assume independent per-step noise, whereas correlated-noise mechanisms assume static clipping; to our knowledge, no existing framework accommodates both.

\section{Methodology}
\label{sec:method}
\subsection{Normalized Gradients}
\label{subsec:normalized-gradients}
The proposed method (DCMF) combines time-varying clipping with a correlated-noise matrix mechanism. The key idea is to normalize the dynamically clipped gradients before applying the private mechanism so that the privacy-sensitive sequence has a uniform norm bound, while the clipping schedule appears as a diagonal transformation of the workload. Let $\mathcal{B}_t$ denote the minibatch drawn at step $t$ according to the participation schema $\Pi$ (expected size $B$). For each sample $x\in\mathcal{B}_t$, let $\vect{v}_{t,x}=\nabla_{\vect{\theta}}\ell(\vect{\theta}_t,x)$ and clip it at the public threshold $\zeta_t>0$ as in~\eqref{eq:clip}. The privacy-sensitive object in our construction is the \emph{normalized clipped sum}, from which the clipped gradient sum is recovered by public rescaling:
\begin{IEEEeqnarray}{c}
    \vect{h}_t = \sum_{x \in \mathcal{B}_t}
    \frac{\tn{clip}_{\zeta_t}(\vect{v}_{t,x})}{\zeta_t},
    \,
    \vect{g}_t = \sum_{x \in \mathcal{B}_t}
    \tn{clip}_{\zeta_t}(\vect{v}_{t,x})
    = \zeta_t\, \vect{h}_t.
    \IEEEeqnarraynumspace\label{eq:normgrad}
\end{IEEEeqnarray}
Each per-example contribution to $\vect{h}_t$ has norm at most $1$ regardless of $t$, so $(\vect{h}_t)_{t\in[0:n-1]}$ has unit per-example sensitivity even though $(\vect{g}_t)$ has time-varying scale. Stacking rows into $\mat{H}, \mat{G} \in \mathbb{R}^{n \times m}$ and writing $\mat{D}_\zeta = \mathrm{diag}(\zeta_0, \dots, \zeta_{n-1})$ for the public schedule, $\mat{G} = \mat{D}_\zeta \mat{H}$ and the optimizer-relevant weighted sums become
\begin{equation}
    \mat{S} = \mat{A} \mat{G}
    = (\mat{A} \mat{D}_\zeta) \mat{H}
    \triangleq \mat{A}_{\tn{dyn}} \mat{H} .
    \label{eq:dynamic-workload}
\end{equation}
This is the key modeling step: dynamic clipping is a diagonal transformation of the workload, and training with schedule $(\zeta_t)_{t\in[0:n-1]}$ is the standard private estimation problem of Section~\ref{sec:bg-mf} for the dynamic workload $\mat{A}_{\tn{dyn}}$ with unit-sensitivity inputs.

\subsection{Dynamic Correlated-Noise Mechanism}
\label{subsec:dynamic-correlated-mechanism}

We factorize the dynamic workload with an invertible lower-triangular strategy $\mat{C}$ chosen from public design parameters:
\begin{equation}
    \mat{A}_{\tn{dyn}} = \mat{A} \mat{D}_\zeta = \mat{B} \mat{C},
    \qquad \mat{B} = \mat{A} \mat{D}_\zeta \mat{C}^{-1} .
    \label{eq:dyn-factorization}
\end{equation}
For the geometric schedule in~\eqref{eq:schedule}, define $\mat{D}_{\rho}\eqdef\diag{(\rho_\zeta^{-t/n})_{t\in[0:n-1]}}$ and the normalized decoder $\mat{B}_{\rho}\eqdef\mat{A}\mat{D}_{\rho}\mat{C}^{-1}$. Then $\mat{D}_\zeta=\zeta_0\mat{D}_{\rho}$ and the deployed DCMF decoder is $\mat{B}=\zeta_0\mat{B}_{\rho}$; at $\rho_\zeta=1$, $\mat{B}_{1}=\mat{A}\mat{C}^{-1}=\mat{B}_{\tn{base}}$.
The mechanism releases $\mat{Y} = \mat{C}\mat{H} + \mat{Z}$, with
$\mat{Z} \in \mathbb{R}^{n \times m}$ having i.i.d.\
$\Gauss(0, \nu^2)$ entries, and decodes
\begin{equation}
\begin{aligned}
    \widehat{\mat{S}}
    &= \mat{B}(\mat{C}\mat{H} + \mat{Z})
    = \mat{A} \mat{D}_\zeta (\mat{H} + \mat{C}^{-1} \mat{Z}) \\
    &= \mat{A} \big( \mat{G} + \mat{D}_\zeta \mat{C}^{-1} \mat{Z} \big) .
\end{aligned}
\label{eq:release}
\end{equation}
In the optimizer view, the private update at step $t$ is
\begin{equation}
    \widehat{\vect{g}}_t = \vect{g}_t + \zeta_t\, (\mat{C}^{-1} \mat{Z})[t,:],
    \qquad
    \vect{\theta}_{t+1} = \vect{\theta}_t - \tfrac{\eta}{B}\, \widehat{\vect{g}}_t ,
    \label{eq:dcmf}
\end{equation}
where dividing by the (expected) batch size $B$, a public constant, averages the clipped gradients. Momentum or any linear first-order rule may replace this update; like the averaging, they act on the released $\widehat{\vect{g}}_t$ and are post-processing.
The clipped update and the injected correlated noise are rescaled by the same
public factor $\zeta_t$, while $\mat{C}^{-1}$ induces the temporal
anti-correlations that cancel noise across steps. We use a geometric schedule,
\begin{equation}
    \zeta_t = \zeta_0\, \rho_\zeta^{-t/n}, \qquad \rho_\zeta \ge 1,
    \label{eq:schedule}
\end{equation}
where $\rho_\zeta = 1$ is constant clipping and $\rho_\zeta$ is the only hyperparameter specific to the dynamic variants (selection procedure in Section~\ref{sec:exp}). Since update and noise share the factor $\zeta_t$, a decaying schedule
couples noise decay late in training (once clipping is inactive, only the
noise shrinks) with an implicit step-size decay on the clipped signal.

\paragraph{Privacy.}
The data enter only through $\mat{C}\mat{H} + \mat{Z}$, whose sensitivity is computed on unit-norm contributions and is independent of $\mat{D}_\zeta$, while the decoder is built from public quantities. Formally (proof in App.~B):
\begin{theorem}[Privacy of DCMF]
\label{thm:privacy}
Let $\mC$ be invertible and lower-triangular, $\nu>0$, and $(\zeta_t)_{t\in[0:n-1]}$ any positive, data-independent schedule. Under zero-out adjacency, DCMF (Algorithm~\ref{alg:dcmf}) is $\sens(\mC,\Pi)/\nu$-GDP when $\Pi$ is the cyclic schema; when $\Pi$ is the block-cyclic schema with $b$ blocks and $\mC$ is $w$-banded with $w\le b$, it satisfies the $(\epsilon,\delta)$-DP guarantee of the adaptive composition of $\lceil n/b\rceil$ Poisson-subsampled Gaussian mechanisms with sampling rate $q=Bb/N$ and noise multiplier $\nu/\Norm{\mC}_{\tn{col}}$ (DC-DP-SGD is the case $\mC=\mI_n$, $b=1$). In both cases the guarantee equals that of the constant-clip mechanism with the same $(\mC,\Pi,\nu)$ and is independent of $\mat{D}_\zeta$.
\end{theorem}

\emph{Calibration of $\nu$.} Before training: (i) compute $\sens(\mC,\Pi)$ (Theorem~\ref{thm:banded-sens}: $\sqrt{k}\Norm{\mC}_{\tn{col}}$ for cyclic, $\Norm{\mC}_{\tn{col}}$ per round for block-cyclic); (ii) invert the accountant at the target $(\epsilon,\delta)$ for the noise multiplier $\sigma$ ($\mu$-GDP for cyclic, R{\'e}nyi DP for the $\lceil n/b\rceil$ amplified rounds); (iii) set $\nu=\sigma\sens(\mC,\Pi)$. The schedule enters none of these steps (values in App.~A).

\paragraph{Encoder optimization.}
The $w$-banded Toeplitz strategy is parameterized by its first-column coefficients $\vect{\phi} = (c_0, \dots, c_{w-1})$, obtained by solving
\begin{equation}
    \min_{\vect{\phi}}\;
    \sens\big(\mat{C}(\vect{\phi}), \Pi\big)^2
    \,\big\| \mat{A}_{\tn{pre}}\, \mat{C}(\vect{\phi})^{-1} \big\|_{\tn{F}}^2 ,
    \label{eq:strategy-opt}
\end{equation}
where $\|\cdot\|_{\tn{F}}$ is the Frobenius norm and $\sens(\mat{C}(\vect{\phi}),\Pi)$ is the participation-calibrated unit-sensitivity term. This objective is the noise that reaches the trajectory per unit of privacy: since $\nu=\sigma\sens(\mC,\Pi)$ with $\sigma$ fixed by the accountant, $\E\Norm{\mat{B}_{\tn{base}}\mZ}_{\tn{F}}^2=\sigma^2 m$ times~\eqref{eq:strategy-opt}, so solving it selects, offline and from public quantities, the noise anti-correlation that minimizes this error. Because~\eqref{eq:strategy-opt} uses the fixed prefix workload $\mA_{\tn{pre}}$ rather than $\mA\mat{D}_\zeta$, each dynamic method shares its constant-clip counterpart's $\mC$. For the banded Toeplitz schemas used here, Theorem~\ref{thm:banded-sens} gives $\sens(\mat{C}(\vect{\phi}),\Pi)^2=k\|\mat{C}(\vect{\phi})\|_{\tn{col}}^2$, where $k$ is fixed during encoder optimization and therefore does not affect the minimizer. Both factors are differentiable in $\vect{\phi}$ and evaluated without materializing any $n \times n$ matrix, so the objective is minimized by automatic differentiation with the limited-memory quasi-Newton method L-BFGS, initialized at the optimal Toeplitz coefficients.

\paragraph{Computation.}
Although $\mat{B} = \mat{A} \mat{D}_\zeta \mat{C}^{-1}$ is neither Toeplitz nor banded, DCMF never forms it: the loop only needs $\widetilde{\vect{z}}_t = (\mat{C}^{-1}\mat{Z})[t,:]$, generated online. For a $w$-banded Toeplitz $\mat{C}$ with coefficients $(c_j)_{j\in[0:w-1]}$ and $c_0\neq0$ (since $\mC$ is invertible), the identity $\mat{C}\widetilde{\mat{Z}} = \mat{Z}$ gives the recurrence
\begin{equation}
    \widetilde{\vect{z}}_t = \frac{1}{c_0}
    \Big( \vect{z}_t - \sum_{j=1}^{w-1} c_j\, \widetilde{\vect{z}}_{t-j} \Big),
    \quad \widetilde{\vect{z}}_{t-j} \triangleq \vect{0} \text{ for } t < j,
    \label{eq:recurrence}
\end{equation}
so the correlated noise costs $O(wm)$ time and memory from the last $w-1$
rows~\cite{choquettechoo2023banded,dvijotham2024efficient}, and the rescaling
by $\zeta_t$ is elementwise. The schedule adds no overhead over the
constant-clip mechanism.

\begin{algorithm}[t]
\caption{DCMF training}
\label{alg:dcmf}
\textbf{Input}: dataset $\set{D}$; steps $n$; schema $\Pi$ (batch size $B$, expected under Poisson sampling; blocks $b$); $\zeta_0$, $\rho_\zeta$; band width $w$; noise scale $\nu$ (calibrated as in Sec.~\ref{subsec:dynamic-correlated-mechanism}); learning rate $\eta$\\
\textbf{Output}: private model $\vect{\theta}_n$
\begin{algorithmic}[1]
\STATE $\mat{C} \leftarrow$ optimize $w$-banded Toeplitz coefficients by~\eqref{eq:strategy-opt} \COMMENT{offline, L-BFGS}
\STATE $\vect{\theta}_0 \leftarrow$ initialize
\FOR{$t = 0,\dots,n-1$}
    \STATE $\zeta_t \leftarrow \zeta_0\,\rho_\zeta^{-t/n}$ \COMMENT{public schedule,~\eqref{eq:schedule}}
    \STATE Draw $\mathcal B_t$ according to $\Pi$
    \STATE $\vect{h}_t \leftarrow \sum_{x\in\mathcal B_t}\tn{clip}_{\zeta_t}\!\big(\nabla_{\vect{\theta}}\ell(\vect{\theta}_t,x)\big)/\zeta_t$ \COMMENT{by~\eqref{eq:normgrad}}
    \STATE Sample $\vect{z}_t\sim\Gauss(\vect{0},\nu^2 \mat{I}_m)$; form $\widetilde{\vect{z}}_t$ by~\eqref{eq:recurrence}
    \STATE $\widehat{\vect{g}}_t \leftarrow \zeta_t(\vect{h}_t+\widetilde{\vect{z}}_t)$ \COMMENT{as in~\eqref{eq:dcmf}}
    \STATE $\vect{\theta}_{t+1}\leftarrow \vect{\theta}_t-\tfrac{\eta}{B}\,\widehat{\vect{g}}_t$ \COMMENT{or any linear optimizer with workload $\mat{A}$}
\ENDFOR
\STATE \textbf{return} $\vect{\theta}_n$
\end{algorithmic}
\end{algorithm}

\begin{table}[t]
\centering
\small
\setlength{\tabcolsep}{3pt}
\begin{tabular}{@{}llll@{}}
\toprule
$\mat{C}$ & Participation & Constant clip & \textbf{Dynamic clip} \\
\midrule
$\mat{I}_n$ & Poisson (amp.) & DP-SGD & DC-DP-SGD \\
BT & cyclic & BandMF & \textbf{DC-BandMF} \\
BT & block-cyc.\ (amp.) & BandMF-amp & \textbf{DC-BandMF-amp} \\
\bottomrule
\end{tabular}
\caption{Evaluated methods (BT: banded Toeplitz). Each dynamic method has exactly its constant-clip counterpart's guarantee (Theorem~\ref{thm:privacy}).}
\label{tab:variants}
\end{table}

\paragraph{Variants.}
Instantiating $\mat{C}$ and the participation schema yields the methods we evaluate (Table~\ref{tab:variants}). \textbf{DC-BandMF} uses a $w$-banded Toeplitz strategy under cyclic participation with $w$ at most the epoch separation, so $\sens(\mat{C},\Pi) = \sqrt{k}\,\|\mat{C}\|_{\tn{col}}$, accounted exactly in $\mu$-GDP. \textbf{DC-BandMF-amp} uses the same strategy with block-cyclic Poisson sampling, accounted as $\lceil n/b\rceil{}$ amplified subsampled-Gaussian rounds. \textbf{DC-DP-SGD} sets $\mat{C} = \mat{I}_n$ with Poisson sampling, recovering Dynamic DP-SGD~\cite{du2021dynamic}. Setting $\rho_\zeta = 1$ yields the constant-clip counterparts DP-SGD, BandMF, and BandMF-amp, so each comparison is at identical $(\epsilon,\delta)$ and mechanism, isolating the effect of the schedule. Since the schedule is post-processing for any accountant of $\mC\mH+\mZ$, other correlated mechanisms compose with DCMF in the same way: near-exact privacy amplification (NEPA)~\cite{choquettechoo2025nearexact} yields a direct instantiation (DC-NEPA).

\paragraph{Relation to learning-rate decay and adaptive clipping.}
Learning-rate-aware factorizations~\cite{denisov2022improved,kalinin2026learning} keep a constant clip and optimize $\mC$ for a scheduled workload; DCMF fixes $\mC$ and moves the schedule to the sensitivity side, making $\sens(\mC,\Pi)$ schedule-independent, and the two compose. For momentum-free SGD with \emph{every} per-example gradient clipped, DCMF coincides with constant clipping plus learning-rate decay $\eta_t\propto\zeta_t$; they differ under momentum and, fundamentally, once clipping is inactive, when DCMF applies the unattenuated gradient with noise shrunk by $\zeta_t$, whereas learning-rate decay shrinks both (tested in Section~\ref{sec:exp}). Data-dependent schedules are discussed in App.~B.

\begin{table*}[t]
\centering
\small
\setlength{\tabcolsep}{4pt}
\begin{tabular*}{\textwidth}{@{\extracolsep{\fill}}lc*{6}{c}}
\toprule
\multirow{2}{*}{Datasets} & Privacy budget $\epsilon$ & \multicolumn{6}{c}{Methods}\\
\cmidrule(lr){3-8}
 & ($\delta=10^{-5}$) & DP-SGD & \shortstack{BandMF\\(cyclic)} & \shortstack{BandMF-amp\\(block-cyclic)} & DC-DP-SGD & \shortstack{\textbf{DC-BandMF}\\(cyclic)} & \shortstack{\textbf{DC-BandMF-amp}\\(block-cyclic)} \\
\midrule
\multirow{4}{*}{FMNIST}
& $\epsilon=2$ & 71.7$\pm$0.3 & 76.3$\pm$0.5 & 79.6$\pm$0.5 & 75.8$\pm$0.7 & 80.0$\pm$0.2 & \textbf{81.6$\pm$0.2} \\
& $\epsilon=4$ & 73.9$\pm$0.6 & 81.1$\pm$0.5 & 81.2$\pm$0.3 & 78.2$\pm$0.5 & \textbf{82.2$\pm$0.4} & \textbf{82.4$\pm$0.3} \\
& $\epsilon=8$ & 76.0$\pm$0.7 & 82.1$\pm$0.2 & 82.2$\pm$0.2 & 79.7$\pm$0.5 & 82.5$\pm$0.3 & \textbf{82.9$\pm$0.2} \\
& $\epsilon=12$ & 77.3$\pm$0.9 & 82.7$\pm$0.1 & 82.7$\pm$0.3 & 80.3$\pm$0.6 & \textbf{83.5$\pm$0.4} & \textbf{83.8$\pm$0.4} \\
\midrule
\multirow{4}{*}{SVHN}
& $\epsilon=2$ & 54.9$\pm$1.8 & 57.9$\pm$4.5 & 58.2$\pm$1.9 & 66.1$\pm$0.9 & 67.0$\pm$0.8 & \textbf{69.4$\pm$0.8} \\
& $\epsilon=4$ & 72.6$\pm$0.6 & 76.9$\pm$0.9 & 74.2$\pm$0.4 & 74.5$\pm$0.8 & \textbf{79.7$\pm$0.4} & 78.3$\pm$0.2 \\
& $\epsilon=8$ & 82.4$\pm$0.4 & 80.5$\pm$0.7 & \textbf{82.8$\pm$0.2} & 81.3$\pm$0.3 & \textbf{83.2$\pm$0.6} & 82.4$\pm$0.2 \\
& $\epsilon=12$ & 85.3$\pm$0.2 & 82.7$\pm$0.5 & \textbf{85.7$\pm$0.3} & 82.7$\pm$0.5 & 84.0$\pm$0.3 & 84.3$\pm$0.4 \\
\midrule
\multirow{4}{*}{CIFAR-10}
& $\epsilon=2$ & 26.5$\pm$0.6 & 23.9$\pm$0.7 & 25.1$\pm$1.4 & \textbf{39.1$\pm$0.7} & \textbf{39.4$\pm$0.6} & \textbf{39.5$\pm$1.5} \\
& $\epsilon=4$ & 44.0$\pm$0.9 & 45.1$\pm$0.9 & 45.6$\pm$0.8 & 53.8$\pm$0.4 & \textbf{54.8$\pm$0.1} & \textbf{54.7$\pm$0.6} \\
& $\epsilon=8$ & 56.9$\pm$0.5 & 59.7$\pm$0.3 & 59.1$\pm$0.9 & 58.1$\pm$0.6 & \textbf{61.1$\pm$0.3} & 60.5$\pm$1.0 \\
& $\epsilon=12$ & 60.3$\pm$0.6 & 61.7$\pm$0.2 & \textbf{62.7$\pm$0.8} & 60.0$\pm$1.1 & 61.3$\pm$0.5 & \textbf{62.8$\pm$0.9} \\
\bottomrule
\end{tabular*}
\caption{Test accuracy (\%, mean$\pm$std over $3$ seeds) for different privacy levels. All methods are calibrated to the same privacy budget. Bold: the best mean and every method whose mean lies within one standard deviation of it (statistical ties).}
\label{tab:main-results}
\end{table*}

\section{Theoretical Analysis}
\label{sec:theoretical-analysis}

We analyze Algorithm~\ref{alg:dcmf} using SGD without momentum, a fixed batch size $B$, and per-example clipping \emph{before} averaging, i.e., the deployed update. Writing $\mathcal{B}_t=\{x_{t,1},\dots,x_{t,B}\}$ and $\vect{v}_{t,i}\triangleq\vect{v}_{t,x_{t,i}}=\nabla_{\vect{\theta}}\ell(\vth_t,x_{t,i})$ as in Section~\ref{subsec:normalized-gradients}, the mean parameterization of Algorithm~\ref{alg:dcmf} is
\begin{IEEEeqnarray*}{rCl}
\vth_{t+1}&=&\vth_t-\eta\big(\check{\vg}_t+\zeta_t(\mC^{-1}\overline{\mZ})[t,:]\big),\\
\check{\vg}_t&=&\frac{1}{B}\sum_{i=1}^{B}\tn{clip}_{\zeta_t}(\vect{v}_{t,i}),
\end{IEEEeqnarray*}
with $\overline{\mZ}=\mZ/B$ and $\Norm{\check{\vg}_t}\le\zeta_t$. Proofs are in Apps.~C--D.

\begin{assumption}
\label{ass:conv}
(a)~\emph{Noise:} the rows of $\overline{\mZ}$ are independent $\Gauss(\vect{0},\overline{\nu}^{\,2}\mI_m)$ vectors, where $\overline{\nu}\triangleq\nu/B$. (b)~\emph{Objective:} the training objective $F(\vth)\triangleq\frac{1}{N}\sum_{j=1}^{N}\ell(\vth,x_j)$ is convex and $L$-smooth with minimizer $\vth^\star$ and $F^\star = F(\vth^\star)$. (c)~\emph{Bounded iterates:} $\Norm{\vth_t-\vth^\star}\le D$ for every $t\in[0:n]$.
\end{assumption}

For $\rho\geq1$, recall $\mat{D}_{\rho}$ and $\Bmat_{\rho}=\mA\mat{D}_{\rho}\mC^{-1}$ (so $\Bmat_1=\mat{B}_{\tn{base}}$), and let $\vbias_t^{\rho}$ be row $t$ of $\Bmat_\rho$, with $\vbias_0^{\rho}=\vect{0}$.
For an integer window length $\tau\geq1$, define
\begin{IEEEeqnarray*}{rCl}
R(\Bmat_{\rho},\tau)
&\eqdef&
\frac{1}{\tau}\sum_{t=1}^{n}\Norm{\vbias_t^{\rho}-\vbias_{\lfloor t/\tau\rfloor\tau}^{\rho}}^2
\nonumber\\
&& +\>\sum_{j=1}^{\lfloor n/\tau\rfloor}\Norm{\vbias_{j\tau}^{\rho}-\vbias_{(j-1)\tau}^{\rho}}^2
+\Norm{\vbias_{\lfloor n/\tau\rfloor\tau}^{\rho}}^2.
\end{IEEEeqnarray*}

\subsection{High-Probability Convergence under Heavy-Tailed Gradients}
\label{subsec:hp-heavy-tail}

Following~\citet{nguyen2023improved}, let $\set{F}_t$ contain the randomness revealed before sampling the stochastic gradient at step $t$, and set $\zeta_t(\rho)=\zeta_0\rho^{-t/n}$.

\begin{assumption}[Per-example heavy-tailed oracle]
\label{ass:heavy-tail}
For some $\alpha\in(1,2]$ and $\upsilon>0$, for every $t\in[0:n-1]$ and $i\in[1:B]$,
$\E[\vect{v}_{t,i}\mid\set{F}_t]=\nabla F(\vth_t)$ and $\E[\Norm{\vect{v}_{t,i}-\nabla F(\vth_t)}^\alpha\mid\set{F}_t]\leq\upsilon^\alpha$ a.s.
\end{assumption}
The analysis does not require independence within a batch but, unlike Theorem~\ref{thm:privacy}, assumes fixed-size sampling.

Applying Lemma~B.1 of~\citet{khah2026differentially} per example gives bounds $\beta_t(\rho)$ on the clipping bias and $V_t(\rho)$ on the variance of $\check{\vg}_t$ (App.~C); for $\zeta_t>2LD$, $\beta_t\propto\upsilon^\alpha/\zeta_t^{\alpha-1}$ and $V_t\propto\upsilon^\alpha\zeta_t^{2-\alpha}$. Let $\overline{\beta}_n(\rho)$ and $\overline{V}_n(\rho)$ be their averages over $t\in[0:n-1]$, $q_{\tn{noise},n}(\rho)\eqdef\frac{1}{n}\sum_{t=0}^{n-1}\rho^{-2t/n}$, and $\underline{a}_n(\rho)\eqdef\min\{1,\zeta_0\rho^{-(n-1)/n}/(2LD)\}$.

\begin{theorem}[High-probability convergence of DCMF]
\label{thm:hp-convergence}
For the per-example-clipped update above, let Assumptions~\ref{ass:conv} and~\ref{ass:heavy-tail} hold, let $\eta\leq1/(4L)$, and set $\tau_\eta\eqdef\lfloor1/(\eta L)\rfloor$. Then, for every confidence level $\gamma\in(0,1)$, with probability at least $1-\gamma$,
\begin{IEEEeqnarray}{rCl}
\frac{1}{n}\sum_{t=0}^{n-1}\bigl(F(\vth_t)-F^\star\bigr)
&\leq&
\frac{O(1)}{\underline{a}_n(\rho_\zeta)}
\Biggl[
\frac{D^2}{\eta n}
+E_{\tn{grad}}(\gamma;\rho_\zeta)
\nonumber\\
&& +\>E_{\tn{clip}}(\rho_\zeta)
+E_{\tn{DP}}(\gamma;\rho_\zeta)
\Biggr],\IEEEeqnarraynumspace\label{eq:hp-main-bound}
\end{IEEEeqnarray}
where $E_{\tn{clip}}(\rho)\eqdef D\overline{\beta}_n(\rho)$,
\begin{IEEEeqnarray*}{rCl}
E_{\tn{grad}}(\gamma;\rho)
&\eqdef&
D\sqrt{\frac{\overline{V}_n(\rho)}{n}\log\frac{4}{\gamma}}
+\frac{D\zeta_0}{n}\log\frac{4}{\gamma}
\\
&&+\>\eta\zeta_0^2q_{\tn{noise},n}(\rho),
\\
E_{\tn{DP}}(\gamma;\rho)
&\eqdef&
\frac{\eta\overline{\nu}^{\,2}\zeta_0^2}{n}
R\!\left(\Bmat_{\rho},\tau_\eta\right)
\left(m+\log\frac{2n^2}{\gamma}\right).\IEEEeqnarraynumspace
\end{IEEEeqnarray*}
\end{theorem}

By convexity, the bound also covers the averaged iterate $\overline{\vth}_n\triangleq\frac1n\sum_{t<n}\vth_t$ but, as is standard~\cite{koloskova2023gradient,nguyen2023improved}, not the last iterate $\vth_n$; returning $\overline{\vth}_n$ is post-processing.

\paragraph{Interpretation.} $D^2/(\eta n)$ is the noiseless optimization error, $E_{\tn{grad}}$ the sampling fluctuation, $E_{\tn{clip}}$ the clipping bias, and $E_{\tn{DP}}$ the privacy-noise cost; $R$ sums the covariances of the noise increments over windows of length $\tau_\eta$, which correlation shrinks and the schedule discounts (App.~C). With $\rho_\zeta=1$ and $\mC=\mI_n$ the bound recovers~\citet{koloskova2023gradient} and~\citet{nguyen2023improved}. \emph{Bounded iterates.} $D$ is assumed; projecting onto a public ball enforces it at no privacy cost (App.~C).

\begin{corollary}[Geometric decay improves the bound]
\label{cor:hp-geometric-improvement}
Let the assumptions of Theorem~\ref{thm:hp-convergence} hold, fix $B$, $\eta$, $\mC$, $\nu$, $L$, $D$, $\alpha$, $\upsilon$, and $\gamma$, and let $U(\rho)$ denote the right-hand side of~\eqref{eq:hp-main-bound} with $\rho_\zeta=\rho$. Suppose $n\geq2$, $\zeta_0>2LD$, and $R(\Bmat_{\rho},\tau_\eta)/R(\Bmat_{1},\tau_\eta)=q_{\tn{noise},n}(\rho)+o(\rho-1)$ as $\rho\downarrow1$. If
\begin{IEEEeqnarray*}{c}
E_{\tn{DP}}(\gamma;1)+E_{\tn{quad}}(1)+\tfrac{2-\alpha}{4}E_{\tn{var}}(\gamma;1)>\tfrac{\alpha-1}{2}E_{\tn{clip}}(1),
\end{IEEEeqnarray*}
then there exists $\rho_1>1$ such that $U(\rho)<U(1)$ for all $\rho\in(1,\rho_1)$.
\end{corollary}
Here $E_{\tn{var}}$ and $E_{\tn{quad}}$ are the first and last terms of $E_{\tn{grad}}$. The condition holds for all sufficiently large $\nu$, since $E_{\tn{DP}}(\gamma;1)$ grows with $\overline{\nu}^{\,2}=\nu^2/B^2$ while the other terms do not depend on $\nu$.

\emph{Benefit of combination.} If $E^{\mC}_{\tn{DP}}(\gamma;1)<E^{\mI_n}_{\tn{DP}}(\gamma;1)$, every sufficiently mild $\rho_\zeta>1$ makes the bound for $(\mC,\rho_\zeta)$ strictly smaller than for correlation alone, $(\mC,1)$, and for dynamic clipping alone, $(\mI_n,\rho_\zeta)$ (App.~C).

\emph{Nonconvex objectives.} App.~D proves an analogous stationarity bound for $L$-smooth nonconvex $F$.

\section{Experiments}
\label{sec:exp}
\paragraph{Setup.}
We train image classifiers from scratch on FMNIST, SVHN, and
CIFAR-10 (MNIST and EuroSAT in App.~E) at $\epsilon \in \{2, 4, 8, 12\}$, $\delta = 10^{-5}$. FMNIST uses a
one-hidden-layer
MLP ($0.10$M parameters, $B=64$, $1{,}475$ steps, $k=2$ epochs of
participation); SVHN/CIFAR-10 use a six-layer tanh CNN ($0.30$M
parameters, $7{,}350$ steps; $B=4{,}096$ on SVHN and $B=1{,}024$ on
CIFAR-10, $k=433$/$154$ epochs; random crops on both, horizontal
flips on CIFAR-10 only), the standard from-scratch DP models of prior correlated-noise studies. All methods use SGD with momentum $0.9$,
learning rate $0.25$, and clip $\zeta_0 = 1$.
Strategies are column-normalized banded Toeplitz matrices with band
$w = \min(\text{steps/epoch}, 48)$ for the cyclic variants ($w=17$ on
SVHN, $w=48$ elsewhere)
and block count $b$ for the block-cyclic variants.
Results are mean$\pm$std over $3$ seeds.

\paragraph{Tuning procedure.} $\eta$, $\zeta_0$, and the $w$ rule are shared; $b\in\{2,4,8,16,32\}$ is tuned on the same grid for both block-cyclic methods; $\rho_\zeta\in\{2,4,6,8,10\}$ exists only for dynamic variants. We report the configuration with the best mean final test accuracy over $3$ seeds. An untuned $\rho_\zeta=3$ preserves every claim (App.~E); private selection can be accounted for~\cite{papernot2022hyperparameter}. Full details in App.~A.

\begin{table}[t]
\centering
\small
\setlength{\tabcolsep}{4.5pt}
\begin{tabular}{llcccc}
\toprule
Dataset & Effect & $\epsilon=2$ & $\epsilon=4$ & $\epsilon=8$ & $\epsilon=12$ \\
\midrule
\multirow{2}{*}{FMNIST} & Dyn.\ clip & $+3.3$ & $+2.2$ & $+1.6$ & $+1.6$ \\
 & Corr.\ mech. & $+4.4$ & $+5.6$ & $+4.5$ & $+4.3$ \\
\midrule
\multirow{2}{*}{SVHN} & Dyn.\ clip & $+10.5$ & $+2.9$ & $+0.4$ & $-0.9$ \\
 & Corr.\ mech. & $+2.0$ & $+4.8$ & $0.0$ & $-0.7$ \\
\midrule
\multirow{2}{*}{CIFAR-10} & Dyn.\ clip & $+14.2$ & $+9.5$ & $+1.3$ & $-0.2$ \\
 & Corr.\ mech. & $-1.2$ & $+1.1$ & $+2.9$ & $+1.4$ \\
\bottomrule
\end{tabular}
\caption{Decomposition of test accuracy (\%). \emph{Dyn.\ clip}: average gain of each DC method over its constant-clip counterpart (fixed mechanism). \emph{Corr.\ mech.}: average gain of cyclic BandMF over Poisson DP-SGD, with and without the schedule, each with its own participation and accountant (end-to-end effect of switching mechanism).}
\label{tab:decomposition}
\end{table}

\begin{table*}[t]
\centering
\small
\setlength{\tabcolsep}{3pt}
\begin{minipage}[t]{0.36\textwidth}
\centering
\begin{tabular}{@{}lccc@{}}
\toprule
$\rho_\zeta$ & \shortstack{DC-\\DP-SGD} & \shortstack{DC-\\BandMF} & \shortstack{DC-Band-\\MF-amp} \\
\midrule
2  & 51.2$\pm$0.3 & 52.0$\pm$0.8 & 52.0$\pm$1.0 \\
4  & 53.2$\pm$0.3 & 54.3$\pm$0.5 & 54.5$\pm$0.5 \\
6  & \textbf{53.8$\pm$0.4} & 54.5$\pm$0.2 & \textbf{54.7$\pm$0.6} \\
8  & 53.6$\pm$0.5 & \textbf{54.8$\pm$0.1} & 54.6$\pm$0.4 \\
10 & 53.6$\pm$0.4 & 54.5$\pm$0.2 & 54.5$\pm$0.6 \\
\bottomrule
\end{tabular}\\[2pt]
(a) Decay rate $\rho_\zeta$.
\end{minipage}\hfill
\begin{minipage}[t]{0.33\textwidth}
\centering
\begin{tabular}{@{}llcc@{}}
\toprule
$b$ & $p$ & \shortstack{BandMF-\\amp} & \shortstack{DC-Band-\\MF-amp} \\
\midrule
2  & 0.04 & 45.1$\pm$0.7 & 52.9$\pm$0.2 \\
4  & 0.08 & \textbf{45.6$\pm$0.9} & 53.4$\pm$1.0 \\
8  & 0.16 & 45.0$\pm$1.0 & \textbf{53.9$\pm$0.8} \\
16 & 0.33 & 44.9$\pm$0.7 & 53.6$\pm$0.6 \\
32 & 0.66 & 45.0$\pm$0.3 & 53.6$\pm$0.8 \\
\bottomrule
\end{tabular}\\[2pt]
(b) Block count $b$.
\end{minipage}\hfill
\begin{minipage}[t]{0.25\textwidth}
\centering
\begin{tabular}{@{}lcc@{}}
\toprule
$w$ & BandMF & DC-BandMF \\
\midrule
4  & 12.7$\pm$0.9 & 22.7$\pm$0.4 \\
8  & 20.4$\pm$1.2 & 35.5$\pm$0.5 \\
16 & 27.3$\pm$0.7 & 42.3$\pm$1.3 \\
32 & 38.7$\pm$0.6 & 49.9$\pm$0.4 \\
48 & \textbf{45.1$\pm$0.6} & \textbf{53.4$\pm$0.4} \\
\bottomrule
\end{tabular}\\[2pt]
(c) Band width $w$.
\end{minipage}
\caption{Ablations on CIFAR-10 at $\epsilon=4$ ($p=Bb/N$ is the per-round sampling rate; (b), (c) use $\rho_\zeta=4$; independent reruns).}
\label{tab:ablations}
\end{table*}

\paragraph{Main results.}
Table~\ref{tab:main-results} reports final test accuracy. A DC variant has the best mean in every $\epsilon \in \{2, 4\}$ setting (DC-BandMF-amp most often; $+14.5$\% over DP-SGD on SVHN at $\epsilon=2$) and in five of the six $\epsilon \in \{8, 12\}$ settings, the exception being BandMF-amp on SVHN at $\epsilon=12$, where its multi-participation cost is affordable; a DC variant is always within $1.4$\% of the best. On CIFAR-10 at $\epsilon=2$, all three DC variants gain $12.6$--$15.5$\% over their constant-clip counterparts. At $\epsilon=2$ most of this gain comes from the schedule alone, as Corollary~\ref{cor:hp-geometric-improvement} predicts, while correlation's contribution grows with $\epsilon$; a combined variant is best in $11$ of $12$ settings.
On EuroSAT with a ResNet-18~\cite{helber2019eurosat,he2016deep}, DC-BandMF-amp is best at every budget ($77.5\%$ vs.\ $71.9\%$ for the best baseline at $\epsilon=2$; App.~E).

With correlated noise, a matched learning-rate decay $\eta_t\propto\zeta_t$ with constant clipping trails DC-BandMF by $2.2$--$4.4\%$ on MNIST/FMNIST; with independent noise the two are comparable (App.~E).

\begin{figure}[t]
\centering
\begin{subfigure}[t]{0.49\linewidth}
    \centering
    \includegraphics[width=\linewidth]{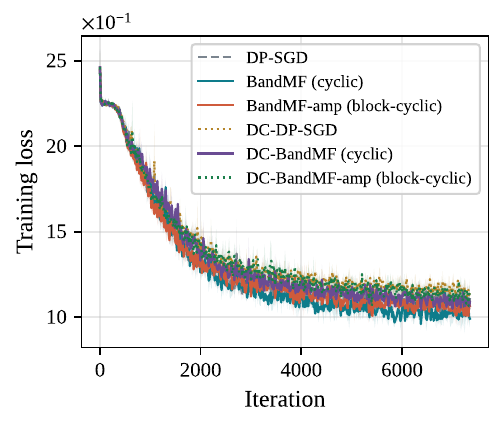}
    \caption{SVHN, training loss}
    \label{fig:loss-svhn}
\end{subfigure}
\hfill
\begin{subfigure}[t]{0.49\linewidth}
    \centering
    \includegraphics[width=\linewidth]{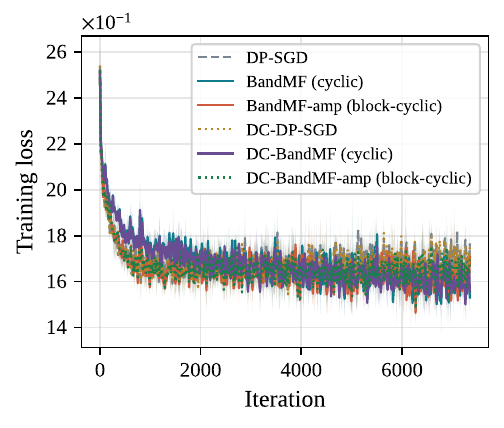}
    \caption{CIFAR-10, training loss}
    \label{fig:loss-cifar10}
\end{subfigure}
\\[0.6ex]
\begin{subfigure}[t]{0.49\linewidth}
    \centering
    \includegraphics[width=\linewidth]{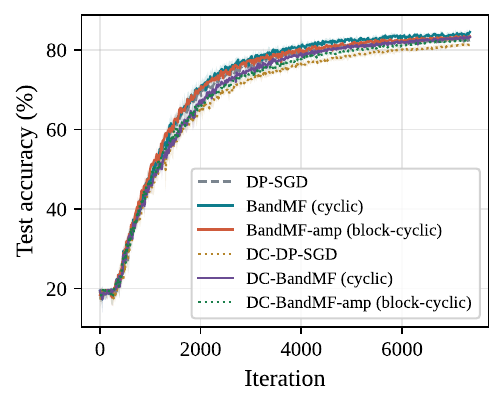}
    \caption{SVHN, test accuracy}
    \label{fig:acc-svhn}
\end{subfigure}
\hfill
\begin{subfigure}[t]{0.49\linewidth}
    \centering
    \includegraphics[width=\linewidth]{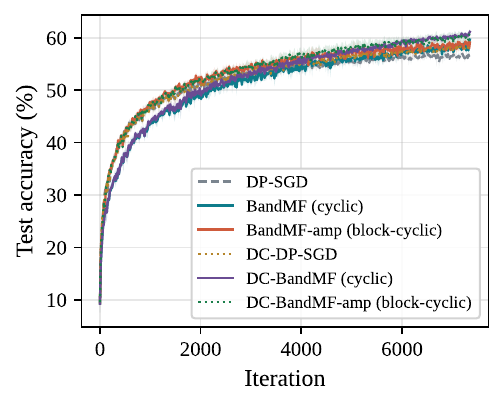}
    \caption{CIFAR-10, test accuracy}
    \label{fig:acc-cifar10}
\end{subfigure}
\caption{Training loss and test accuracy at $\epsilon = 8$.}
\label{fig:curves}
\end{figure}

\begin{figure}[t]
\centering
\begin{subfigure}[t]{0.99\linewidth}
    \centering
    \includegraphics[width=\linewidth]{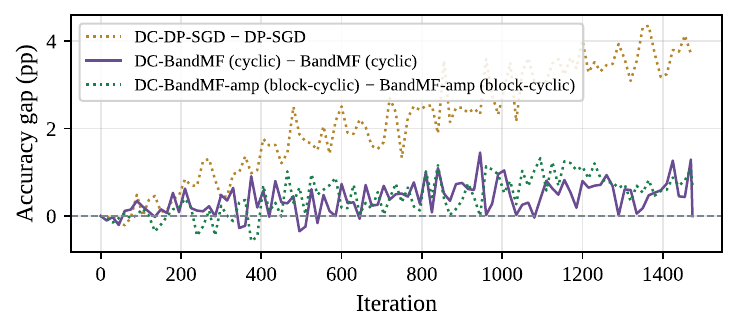}
    \caption{FMNIST}
    \label{fig:dynclip-fmnist}
\end{subfigure}
\\[0.6ex]
\begin{subfigure}[t]{0.99\linewidth}
    \centering
    \includegraphics[width=\linewidth]{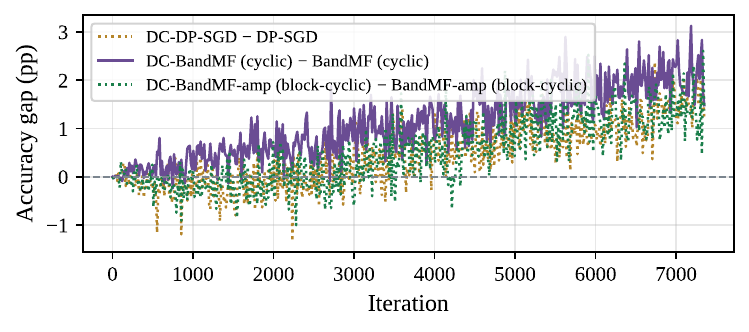}
    \caption{CIFAR-10}
    \label{fig:dynclip-cifar10}
\end{subfigure}
\caption{Test-accuracy gap of each DC method over its constant-clip
counterpart at $\epsilon=8$.}
\label{fig:dynclip}
\end{figure}

\paragraph{Ablation study.}
Table~\ref{tab:decomposition} separates the two ingredients at matched privacy. Dynamic clipping helps most where privacy is tightest ($+14.2\%$ on CIFAR-10, $+10.5\%$ on SVHN at $\epsilon=2$) and fades to at most $1.6\%$ by $\epsilon=8$--$12$, whereas switching to the correlated mechanism does not decay with $\epsilon$ (CIFAR-10: $-1.2\%$ at $\epsilon=2$ to $+2.9\%$ at $\epsilon=8$; FMNIST: $+4.3$ to $+5.6\%$ throughout), except on SVHN, whose short epoch caps the band at $w=17$. The two effects are complementary. Figure~\ref{fig:curves} shows DP-SGD's loss plateauing while the correlated methods keep descending, the signature of cross-step noise cancellation; in Figure~\ref{fig:dynclip}, the DC gap opens late in training, as $\zeta_t$ shrinks the noise while gradients are already small.

\paragraph{Hyperparameter sensitivity.} On CIFAR-10 at $\epsilon=4$ (Table~\ref{tab:ablations}), accuracy saturates at $\rho_\zeta=4$, $b$ balances correlation against amplification, and accuracy increases monotonically in $w$.

\section{Conclusions}
\label{sec:conclusion}
We introduced Dynamic-Clipping Matrix Factorization (DCMF), which combines dynamic clipping with correlated-noise mechanisms at no additional privacy cost. Its convergence analysis (convex and nonconvex) separates the benefits of clipping schedules and noise correlation and shows that geometric decay can beat a static schedule. Across five benchmarks, DCMF outperforms DP-SGD in the high-privacy regime. Future work includes privately learning the clipping schedule, other strategy classes, and large-model private fine-tuning.

\section*{Acknowledgments}
This work was supported in part by the Research Council of Norway (RCN) under the PeerL project (grant 355124) and the SURE-AI Centre (grant 357482).

\bibliography{Belay}

\onecolumn
\appendix
\counterwithin{equation}{section}
\counterwithin{table}{section}
\counterwithin{figure}{section}

\FloatBarrier
\section{Experimental Setup and Implementation Details}
\label{s:app-impl}
Every comparison changes a single ingredient, and every baseline receives the same budget on each hyperparameter it has (Table~\ref{s:tab-protocol}). Optimizer settings are shared and fixed a priori; constant-clip baselines are the $\rho_\zeta=1$ members of each dynamic family. Each method is calibrated to the same $(\eps,\delta)$ in three steps: (i)~$\sens(\mC,\Pi)=\sqrt{k}\Norm{\mC}_{\mathrm{col}}=\sqrt{k}$ (cyclic, column-normalized $\mC$) or $\Norm{\mC}_{\mathrm{col}}=1$ per round (block-cyclic); (ii)~$\sigma$ from the $\mu$-GDP dual (cyclic) or a numerical R{\'e}nyi-DP accountant~\citep{mironov2017renyi} over $\lceil n/b\rceil$ subsampled rounds; (iii)~$\nu=\sigma\sens(\mC,\Pi)$ (Table~\ref{s:tab-sigma}). Strategies are optimized offline by L-BFGS on~\eqref{eq:strategy-opt}~\citep{choquettechoo2023banded}, and the noise is generated online by~\eqref{eq:recurrence}. All runs use JAX/Optax on NVIDIA V100 GPUs (at most one GPU-hour per run; $3\times4\times6\times3=216$ runs, about $200$ GPU-hours, for Table~\ref{tab:main-results}). Seeds are fixed, one YAML file configures every run, and each results file records the effective mechanism parameters. Datasets are the standard public releases; EuroSAT uses a fixed $80/20$ split of the RGB release~\citep{helber2019eurosat}.

\begin{table}[!ht]
\centering
\small
\begin{tabular}{@{}p{0.13\textwidth}p{0.29\textwidth}p{0.29\textwidth}p{0.19\textwidth}@{}}
\toprule
Hyperparameter & Value or grid & Methods & Selection \\
\midrule
Optimizer & SGD, momentum $0.9$ & all six & fixed, shared \\
Learning rate $\eta$ & $0.25$ & all six & fixed, shared \\
Base clip $\zeta_0$ & $1$ & all six & fixed, shared \\
Band $w$ & $\min(\text{steps/epoch},48)$ & BandMF, DC-BandMF & same rule \\
Blocks $b$ & $\{2,4,8,16,32\}$ & BandMF-amp, DC-BandMF-amp & same grid \\
Decay $\rho_\zeta$ & $\{2,4,6,8,10\}$ ($1$ = constant clip) & DC variants & grid \\
Strategy $\mC$ & col.-normalized $w$-banded Toeplitz, Eq.~\eqref{eq:strategy-opt} & all BandMF variants & offline, public \\
Accountant & $\mu$-GDP (cyclic); R{\'e}nyi DP (Poisson, block-cyclic) & per mechanism & target $(\eps,10^{-5})$ \\
\midrule
\multicolumn{4}{@{}p{0.96\textwidth}@{}}{Grid selection: best mean final test accuracy over $3$ seeds (no separate validation split); $\pm$ denotes the population standard deviation over seeds. EuroSAT: $\rho_\zeta=3$, $b=8$ fixed, $2$ seeds.}\\
\bottomrule
\end{tabular}
\caption{Consolidated hyperparameters and selection procedure.}
\label{s:tab-protocol}
\end{table}

\begin{table}[!ht]
\centering
\small
\begin{minipage}[t]{0.49\textwidth}
\centering
\setlength{\tabcolsep}{3pt}
\begin{tabular}{@{}lccccc@{}}
\toprule
Dataset & Mechanism & $\eps{=}2$ & $\eps{=}4$ & $\eps{=}8$ & $\eps{=}12$ \\
\midrule
\multirow{3}{*}{(F)MNIST} & independent & 0.66 & 0.53 & 0.42 & 0.38 \\
 & block-cyclic & 0.83 & 0.65 & 0.51 & 0.44 \\
 & cyclic ($\nu$) & 2.82 & 1.53 & 0.85 & 0.61 \\
\midrule
\multirow{3}{*}{SVHN} & independent & 10.35 & 5.61 & 3.15 & 2.31 \\
 & block-cyclic & 29.18 & 15.74 & 8.70 & 6.24 \\
 & cyclic ($\nu$) & 41.49 & 22.50 & 12.49 & 8.98 \\
\midrule
\multirow{3}{*}{CIFAR-10} & independent & 3.86 & 2.17 & 1.32 & 1.05 \\
 & block-cyclic & 10.75 & 5.84 & 3.28 & 2.40 \\
 & cyclic ($\nu$) & 24.74 & 13.42 & 7.45 & 5.36 \\
\bottomrule
\end{tabular}
\captionof{table}{Calibrated noise ($\delta=10^{-5}$; identical for MNIST and FMNIST). Independent and block-cyclic: per-round noise multiplier $\sigma$. Cyclic: noise scale $\nu=\sqrt{k}\,\sigma$ with $\sigma=1/\mu(\eps,\delta)$ for column-normalized $\mC$ ($k=2/433/154$).}
\label{s:tab-sigma}
\end{minipage}\hfill
\begin{minipage}[t]{0.48\textwidth}
\centering
\setlength{\tabcolsep}{3pt}
\begin{tabular}{@{}p{0.27\linewidth}p{0.69\linewidth}@{}}
\toprule
Component & Configuration \\
\midrule
(F)MNIST & One-hidden-layer MLP, 128 units ($0.10$M param.) \\
SVHN, CIFAR-10 & Six-layer tanh CNN, width 32, mean pooling ($0.30$M param.) \\
EuroSAT & GroupNorm ResNet-18 ($11.2$M param.), RGB $64{\times}64$, $10$ classes, $21{,}600/5{,}400$ split, $B=512$, $n=2{,}100$, $k=50$ \\
Preprocessing & Per-dataset input standardization \\
Augmentation & Random crops (pad 4) for SVHN, CIFAR-10; flips for CIFAR-10 \\
Gradients & Per-example gradients with JAX \\
Optimization & SGD, momentum $0.9$, learning rate $0.25$ \\
\bottomrule
\end{tabular}
\captionof{table}{Models and shared training configuration.}
\label{s:tab-models}
\end{minipage}
\end{table}

\begin{table}[!ht]
\centering
\small
\setlength{\tabcolsep}{4pt}
\begin{tabular}{@{}ll@{\hspace{12pt}}ll@{}}
\toprule
Symbol & Meaning & Symbol & Meaning \\
\midrule
$n,m,N,B$ & steps, dimension, dataset size, batch size & $\sens(\mC,\Pi)$, $\Norm{\mC}_{\tn{col}}$ & unit sensitivity; max column norm \\
$\Pi,k,b,w$ & schema, participations, blocks, band & $\sigma$, $\nu$; $\overline{\nu}=\nu/B$ & multiplier, noise scale; mean scale \\
$\zeta_t=\zeta_0\rho_\zeta^{-t/n}$ & schedule; $\mat{D}_\zeta=\zeta_0\mat{D}_\rho$ & $R(\Bmat_\rho,\tau)$, $\tau_\eta$ & windowed functional; $\lfloor1/(\eta L)\rfloor$ \\
$\vect{v}_{t,i}$, $\vg_{t,i}$ & raw, clipped per-example gradient & $\beta_t,V_t$ & clipping bias, variance bounds \\
$\mA,\mA_{\tn{pre}}$; $\mC$ & workload, prefix sum; strategy & $q_{\tn{noise}},q_{\tn{bias}},q_{\tn{var}}$ & averages of $\rho^{-2t/n}$, $\rho^{(\alpha-1)t/n}$, $\rho^{-(2-\alpha)t/n}$ \\
$\Bmat_\rho=\mA\mat{D}_\rho\mC^{-1}$ & normalized decoder, rows $\vbias_t^\rho$ & $\gamma$ & confidence level of high-probability bounds \\
\bottomrule
\end{tabular}
\caption{Notation.}
\label{s:tab-notation}
\end{table}

\FloatBarrier
\section{Privacy Analysis}
\label{s:app-privacy}
\begin{proof}[Proof of Theorem~\ref{thm:privacy}]
Let $\set{D}\simeq\set{D}'$ differ in $x^\ast$ with pattern $\pi=\pi(x^\ast)\in\Pi$, and let $\Delta\eqdef\mH(\set{D})-\mH(\set{D}')$. By~\eqref{eq:normgrad},
\begin{IEEEeqnarray}{c}
\Delta[t,:]=\zeta_t^{-1}\tn{clip}_{\zeta_t}(\vect{v}_{t,x^\ast})\,\boldsymbol{1}\{t\in\pi\}
\ \Rightarrow\ \Norm{\Delta[t,:]}\le1\ \forall t
\ \Rightarrow\ \Norm{\mC\Delta}_{\mathrm F}\le\sens(\mC,\Pi)
\label{s:eq-priv-sens}
\end{IEEEeqnarray}
by Lemma~\ref{lem:multi-sens} and Theorem~\ref{thm:banded-sens} at unit clip norm, for every schedule $(\zeta_t)$.

\emph{Cyclic.} $\mathcal{M}=\mC\mH+\mZ$ is a Gaussian mechanism, hence $\sens(\mC,\Pi)/\nu$-GDP~\citep{dong2022gaussian}.

\emph{Block-cyclic.} Split the release into rounds, $\mathcal{M}=(\mathcal{M}_j)_{j\in[1:\lceil n/b\rceil]}$, where $\mathcal{M}_j$ holds the rows of round $j$. Example $x^\ast$ enters round $j$ with probability $q=Bb/N$, and, since $\mC$ is $w$-banded with $w\le b$,
\begin{IEEEeqnarray*}{c}
\Norm{\mathcal{M}_j(\set{D})-\mathcal{M}_j(\set{D}')}_{\mathrm F}\le\Norm{\mC}_{\tn{col}}.
\end{IEEEeqnarray*}
Hence $\mathcal{M}$ is an adaptive composition of Poisson-subsampled Gaussians with rate $q$ and multiplier $\nu/\Norm{\mC}_{\tn{col}}$~\citep{choquettechoo2023banded}; $\mC=\mI_n$, $b=1$ gives DC-DP-SGD.

\emph{Post-processing.} By~\eqref{eq:release}--\eqref{eq:dcmf},
\begin{IEEEeqnarray*}{c}
(\vth_t)_{t\in[1:n]}=\Phi\big(\mathcal{M}(\set{D});\,\mA,\mat{D}_\zeta,\mC,\eta,B\big)
\end{IEEEeqnarray*}
with public side inputs. None of the steps involves $\mat{D}_\zeta$.
\end{proof}

\begin{aremark}
(i)~\emph{Adjacency.} All methods are calibrated under zero-out adjacency; replace-one gives $\Norm{\Delta[t,:]}\le2$, scaling every method's sensitivity by at most $2$. (ii)~\emph{Data-dependent schedules.} \eqref{s:eq-priv-sens} only needs $\zeta_t$ fixed before step $t$ from public or previously released DP quantities; private quantiles~\citep{andrew2021differentially} would need joint accounting with the correlated release. (iii)~\emph{Tuning.} Private selection of $\rho_\zeta$ and $b$ can be accounted for with~\citet{papernot2022hyperparameter}.
\end{aremark}

\FloatBarrier
\section{Convex Analysis: Proofs}
\label{s:app-convex}
\paragraph{Per-step bounds.} Let
\begin{IEEEeqnarray*}{c}
s_t\eqdef\Big(LD-\frac{\zeta_t}{2}\Big)_+,\qquad M_t\eqdef\upsilon^\alpha+s_t^\alpha,\qquad
\underline{a}_n(\rho)\eqdef\min\Big\{1,\frac{\zeta_0\rho^{-(n-1)/n}}{2LD}\Big\},
\end{IEEEeqnarray*}
\begin{IEEEeqnarray}{rCl}
\beta_t&\eqdef&\frac{2^{2\alpha-1}\upsilon M_t^{(\alpha-1)/\alpha}}{\zeta_t^{\alpha-1}}+\frac{2^{2\alpha-1}\max\{LD,\zeta_t/2\}M_t}{\zeta_t^{\alpha}}+s_t,\qquad
V_t\eqdef\frac{9(2^{2\alpha-1}+1)}{4}\zeta_t^{2-\alpha}M_t.\label{s:eq-bias}
\end{IEEEeqnarray}
If $\zeta_t>2LD$, then $s_t=0$ and
\begin{IEEEeqnarray*}{c}
\beta_t=3\cdot2^{2\alpha-2}\,\upsilon^\alpha\zeta_t^{1-\alpha},\qquad
V_t=\frac{9}{4}(2^{2\alpha-1}+1)\,\upsilon^\alpha\zeta_t^{2-\alpha}.
\end{IEEEeqnarray*}
Define
\begin{IEEEeqnarray*}{c}
a_t=\min\Big\{1,\frac{\zeta_t}{2\Norm{\nabla F(\vth_t)}}\Big\},\quad
\overline{\vg}_t=a_t\nabla F(\vth_t),\quad
\vect{u}_t=\check{\vg}_t-\E[\check{\vg}_t|\set{F}_t],\quad
\vect{d}_t=\E[\check{\vg}_t|\set{F}_t]-\overline{\vg}_t,
\end{IEEEeqnarray*}
so that $\check{\vg}_t=\overline{\vg}_t+\vect{u}_t+\vect{d}_t$.

\begin{alemma}[Per-example clipping bounds]
\label{s:lem-clip}
Under Assumptions~\ref{ass:conv}(b)--(c) and~\ref{ass:heavy-tail}: $\Norm{\vect{d}_t}\le\beta_t$, $\E[\Norm{\vect{u}_t}^2|\set{F}_t]\le V_t$, and $a_t\ge\underline{a}_n(\rho_\zeta)$ a.s.
\end{alemma}
\begin{proof}
Let $\vg_{t,i}=\tn{clip}_{\zeta_t}(\vect{v}_{t,i})$, so that $\check{\vg}_t=\frac1B\sum_i\vg_{t,i}$, and $\vect{\xi}_{t,i}=\vg_{t,i}-\E[\vg_{t,i}|\set{F}_t]$. Since $\Norm{\nabla F(\vth_t)}\le LD$, \citet[Lemma~B.1]{khah2026differentially} with $\lambda=\zeta_t$ gives, for each $i$,
\begin{IEEEeqnarray*}{c}
\Norm{\E[\vg_{t,i}|\set{F}_t]-\overline{\vg}_t}\le\beta_t,\qquad \E[\Norm{\vect{\xi}_{t,i}}^2|\set{F}_t]\le V_t.
\end{IEEEeqnarray*}
By the triangle and Jensen inequalities (no within-batch independence),
\begin{IEEEeqnarray*}{c}
\Norm{\vect{d}_t}\le\frac1B\sum_i\Norm{\E[\vg_{t,i}|\set{F}_t]-\overline{\vg}_t}\le\beta_t,\qquad
\E\Big[\Big\|\frac1B\sum_i\vect{\xi}_{t,i}\Big\|^2\Big|\set{F}_t\Big]\le\frac1B\sum_i\E[\Norm{\vect{\xi}_{t,i}}^2|\set{F}_t]\le V_t.
\end{IEEEeqnarray*}
Finally $a_t\ge\underline{a}_n$ since $\Norm{\nabla F(\vth_t)}\le LD$ and $\zeta_t\ge\zeta_{n-1}$.
\end{proof}

\begin{alemma}[Fluctuation]
\label{s:lem-mart}
With probability at least $1-\gamma/2$,
\begin{IEEEeqnarray*}{c}
\Big|\frac1n\sum_{t<n}\langle\vect{u}_t,\vth_t-\vth^\star\rangle\Big|\le cD\sqrt{\frac{\overline{V}_n}{n}\log\frac4\gamma}+\frac{cD\zeta_0}{n}\log\frac4\gamma.
\end{IEEEeqnarray*}
\end{alemma}
\begin{proof}
$X_t\eqdef\langle\vect{u}_t,\vth_t-\vth^\star\rangle$ is a martingale difference with $|X_t|\le2D\zeta_0$ and $\E[X_t^2|\set{F}_t]\le D^2V_t$ (Lemma~\ref{s:lem-clip}); apply Freedman's inequality to $\pm X_t$.
\end{proof}

\begin{alemma}[Correlated-noise drift]
\label{s:lem-drift}
Let $\Delta\vth^{\tn{noise}}_{t,s}$ be the noise part of $\vth_t-\vth_s$. With probability at least $1-\gamma/2$, for all $0\le s<t\le n$,
\begin{IEEEeqnarray*}{c}
\Norm{\Delta\vth^{\tn{noise}}_{t,s}}^2\le c\,\eta^2\overline{\nu}^{\,2}\zeta_0^2\Norm{\vbias_t^{\rho}-\vbias_s^{\rho}}^2\Big(m+\log\frac{2n^2}{\gamma}\Big).
\end{IEEEeqnarray*}
\end{alemma}
\begin{proof}
The noise part of $\vth_t$ is
\begin{IEEEeqnarray*}{c}
-\eta\sum_{r<t}\zeta_r(\mC^{-1}\overline{\mZ})[r,:]=-\eta\zeta_0[\Bmat_\rho\overline{\mZ}][t,:]
\ \Rightarrow\
\Delta\vth^{\tn{noise}}_{t,s}=-\eta\zeta_0(\vbias_t^\rho-\vbias_s^\rho)^{\top}\overline{\mZ}\sim\Gauss\big(\vect{0},\ \eta^2\overline{\nu}^{\,2}\zeta_0^2\Norm{\vbias_t^\rho-\vbias_s^\rho}^2\mI_m\big).
\end{IEEEeqnarray*}
A Gaussian norm bound~\citep{laurent2000adaptive} and a union bound over fewer than $n^2$ pairs conclude.
\end{proof}

\begin{proof}[Proof of Theorem~\ref{thm:hp-convergence}]
By convexity and Lemma~\ref{s:lem-clip},
\begin{IEEEeqnarray*}{c}
\underline{a}_n\big(F(\vth_t)-F^\star\big)\le a_t\big(F(\vth_t)-F^\star\big)\le\langle\overline{\vg}_t,\vth_t-\vth^\star\rangle.
\end{IEEEeqnarray*}
Substituting $\check{\vg}_t=\overline{\vg}_t+\vect{u}_t+\vect{d}_t$ into the squared-distance recursion and averaging,
\begin{IEEEeqnarray*}{rCl}
\frac{\underline{a}_n}{n}\sum_{t<n}(F(\vth_t)-F^\star)
&\lesssim&\underbrace{\frac{D^2}{\eta n}+\frac{\eta}{n}\sum_t\zeta_t^2}_{\text{recursion},\ \Norm{\check{\vg}_t}\le\zeta_t}
+\underbrace{\Big|\frac1n\sum_t\langle\vect{u}_t,\vth_t-\vth^\star\rangle\Big|}_{\text{Lemma~\ref{s:lem-mart}}}
+\underbrace{D\overline{\beta}_n}_{\text{Lemma~\ref{s:lem-clip}}}
+\underbrace{E_{\tn{DP}}(\gamma;\rho_\zeta)}_{\text{restart + Lemma~\ref{s:lem-drift}}},
\end{IEEEeqnarray*}
where
\begin{IEEEeqnarray*}{c}
\frac{\eta}{n}\sum_t\zeta_t^2=\eta\zeta_0^2q_{\tn{noise},n},
\end{IEEEeqnarray*}
and the last term uses the restart inequality of~\citet{koloskova2023gradient} with window $\tau_\eta=\lfloor1/(\eta L)\rfloor$. A union bound over the two events gives~\eqref{eq:hp-main-bound}.
\end{proof}

\begin{proof}[Proof of Corollary~\ref{cor:hp-geometric-improvement}]
For $\zeta_0>2LD$ and $\rho\downarrow1$, $\underline{a}_n=1$ and
\begin{IEEEeqnarray*}{c}
E_{\tn{clip}}\propto q_{\tn{bias},n},\quad E_{\tn{var}}\propto\sqrt{q_{\tn{var},n}},\quad E_{\tn{quad}}\propto q_{\tn{noise},n},\quad E_{\tn{DP}}\propto R(\Bmat_\rho,\tau_\eta).
\end{IEEEeqnarray*}
With $\tau_n=\frac{n-1}{n}$,
\begin{IEEEeqnarray*}{c}
q_{\tn{noise},n}'(1)=-\tau_n,\quad q_{\tn{bias},n}'(1)=\tfrac{\alpha-1}{2}\tau_n,\quad q_{\tn{var},n}'(1)=-\tfrac{2-\alpha}{2}\tau_n,\quad E_{\tn{DP}}'(1^+)=-\tau_nE_{\tn{DP}}(1),\\
U'(1^+)=\tau_n\Big[\tfrac{\alpha-1}{2}E_{\tn{clip}}(1)-E_{\tn{DP}}(1)-E_{\tn{quad}}(1)-\tfrac{2-\alpha}{4}E_{\tn{var}}(1)\Big]<0
\end{IEEEeqnarray*}
under the stated condition, which holds for large $\nu$ since $E_{\tn{DP}}\propto\overline{\nu}^{\,2}$.
\end{proof}

\paragraph{Interpretation of $R$ and of the decay condition.} By Lemma~\ref{s:lem-drift}, the noise displacement between steps $s<t$ is Gaussian with covariance $\eta^2\overline{\nu}^{\,2}\zeta_0^2\Norm{\vbias_t^\rho-\vbias_s^\rho}^2\mI_m$, and $R$ sums these increments over windows of length $\tau_\eta$: correlation shrinks $R$ by cancelling noise within a window, and the schedule discounts it through $\mat{D}_\rho$. The scaling condition on $R$ in Corollary~\ref{cor:hp-geometric-improvement} holds approximately for $\mC=\mI_n$ and stationary Toeplitz strategies, and can be checked from public quantities. Decay multiplies the noise terms by $q_{\tn{noise},n}(\rho)<1$ but inflates the bias term. Strong privacy means large $\nu$ (CIFAR-10: $\sigma=3.86$ at $\epsilon=2$ vs.\ $1.05$ at $\epsilon=12$, Table~\ref{s:tab-sigma}), so the noise dominates and decay wins; late in training clipping is inactive and decay reduces only the noise (Figure~\ref{fig:dynclip}).

\begin{acor}[Benefit of combination]
\label{s:cor-comb}
Let the assumptions of Corollary~\ref{cor:hp-geometric-improvement} hold for a strategy $\mC$, calibrate each mechanism to the same $(\epsilon,\delta)$ with its own $\nu$, and let $U(\mC',\rho)$ denote the right-hand side of~\eqref{eq:hp-main-bound} for strategy $\mC'$ and $\rho_\zeta=\rho$. If
\begin{IEEEeqnarray*}{c}
E^{\mC}_{\tn{DP}}(\gamma;1)<E^{\mI_n}_{\tn{DP}}(\gamma;1),
\end{IEEEeqnarray*}
then there exists $\bar\rho>1$ such that, for all $\rho\in(1,\bar\rho)$,
\begin{IEEEeqnarray*}{c}
U(\mC,\rho)<\min\{U(\mC,1),\,U(\mI_n,\rho)\},
\end{IEEEeqnarray*}
i.e., the combination beats correlation alone and dynamic clipping alone.
\end{acor}
The strategy enters only $E_{\tn{DP}}$, which the schedule discounts by $\approx q_{\tn{noise},n}(\rho)$, while the other terms do not depend on $\mC$; this mirrors the additivity in Table~\ref{tab:decomposition}.

\begin{proof}[Proof of Corollary~\ref{s:cor-comb}]
Only $E_{\tn{DP}}$ depends on $\mC$, so
\begin{IEEEeqnarray*}{c}
U(\mC,\rho)-U(\mI_n,\rho)=\frac{O(1)}{\underline{a}_n(\rho)}\Big[E^{\mC}_{\tn{DP}}(\rho)-E^{\mI_n}_{\tn{DP}}(\rho)\Big].
\end{IEEEeqnarray*}
The bracket is continuous in $\rho$ and negative at $\rho=1$, hence negative on some $(1,\rho_1)$. Corollary~\ref{cor:hp-geometric-improvement} gives $U(\mC,\rho)<U(\mC,1)$ on some $(1,\rho_2)$. Take $\bar\rho=\min\{\rho_1,\rho_2\}$.
\end{proof}

\paragraph{Bounded iterates.} The projected update
\begin{IEEEeqnarray*}{c}
\vth_{t+1}=\Pi_\Theta(\vth_t-\eta\widehat{\vg}_t),\qquad \Theta\ni\vth^\star\ \text{public, convex, diameter }D,
\end{IEEEeqnarray*}
enforces Assumption~\ref{ass:conv}(c) and is post-processing (we do not claim the restart argument transfers verbatim). Without projection, let $q_{1,n}(\rho)=\frac1n\sum_t\rho^{-t/n}$ and
\begin{IEEEeqnarray}{c}
D(\gamma)\eqdef\Norm{\vth_0-\vth^\star}+\eta\zeta_0nq_{1,n}(\rho_\zeta)+\eta\overline{\nu}\zeta_0\max_{t\le n}\Norm{\vbias_t^{\rho_\zeta}}\Big(\sqrt{m}+\sqrt{2\log\tfrac{2(n+1)}{\gamma}}\Big).
\label{s:eq-envelope}
\end{IEEEeqnarray}
\begin{aprop}[Unbounded iterates]
\label{s:prop-envelope}
Under Assumptions~\ref{ass:conv}(a)--(b) and~\ref{ass:heavy-tail} (globally) and $\eta\le1/(4L)$,
\begin{IEEEeqnarray*}{c}
\Pr\big(\Norm{\vth_t-\vth^\star}\le D(\gamma)\ \ \forall t\le n\big)\ge1-\gamma/2,
\end{IEEEeqnarray*}
and~\eqref{eq:hp-main-bound} holds with $D$ replaced by $D(\gamma)$ with probability at least $1-2\gamma$.
\end{aprop}
\begin{proof}[Proof sketch]
Unrolling the update,
\begin{IEEEeqnarray*}{c}
\vth_t-\vth^\star=(\vth_0-\vth^\star)-\eta\sum_{s<t}\check{\vg}_s-\eta\zeta_0[\Bmat_\rho\overline{\mZ}][t,:],\qquad
\Big\|\eta\sum_{s<t}\check{\vg}_s\Big\|\le\eta\zeta_0nq_{1,n},
\end{IEEEeqnarray*}
and the last term is $\Gauss(\vect{0},\eta^2\overline{\nu}^{\,2}\zeta_0^2\Norm{\vbias_t^\rho}^2\mI_m)$. A Gaussian norm bound at level $\gamma/(2(n+1))$ and a union bound give the envelope. Rerun the proof of Theorem~\ref{thm:hp-convergence} with the predictable indicator
\begin{IEEEeqnarray*}{c}
I_t=\boldsymbol{1}\{\Norm{\vth_s-\vth^\star}\le D(\gamma)\ \forall s\le t\}
\end{IEEEeqnarray*}
as in Proposition~\ref{s:prop-nc-envelope}, and take a union bound ($\gamma/2+\gamma$).
\end{proof}

\FloatBarrier
\section{Nonconvex Analysis}
\label{s:app-nonconvex}
We combine the clipping lemma of~\citet[Lemma~B.1]{khah2026differentially}, the descent lemma~\citep[Prop.~A.24]{bertsekas1999nonlinear}, and Freedman's inequality as in~\citet[App.~A]{nguyen2023improved}, plus a corrected iterate for the correlated noise. The result is a conservative finite-horizon bound.

\begin{aassumption}
\label{s:ass-nc}
$F$ is $L$-smooth, $F\ge F_{\inf}$, $\Delta_0=F(\vth_0)-F_{\inf}$; Assumption~\ref{ass:heavy-tail} holds conditionally on the past; the rows of $\overline{\mZ}$ are i.i.d.\ $\Gauss(\vect{0},\overline{\nu}^{\,2}\mI_m)$; $\zeta_t$ and $\mC$ are deterministic; and $\Norm{\nabla F(\vth_t)}\le G$ a.s.\ for $t<n$ (removed in Proposition~\ref{s:prop-nc-envelope}).
\end{aassumption}
Let $\beta_t^G,V_t^G$ be~\eqref{s:eq-bias} with $LD$ replaced by $G$, and
\begin{IEEEeqnarray}{c}
a_t=\min\Big\{1,\frac{\zeta_t}{2\Norm{\nabla F(\vth_t)}}\Big\}\ge a_*=\min\Big\{1,\frac{\min_t\zeta_t}{2G}\Big\},\qquad
\vect{r}_t^\top=\sum_{s<t}\zeta_s\vect{e}_s^\top\mC^{-1}\ \ (\text{rows of }\mA_{\tn{pre}}\mat{D}_\zeta\mC^{-1}),\nonumber\\
K_\gamma=\Big(\sqrt m+\sqrt{2\log\tfrac{2n}{\gamma}}\Big)^2,\quad
Q_t=\eta\overline{\nu}\sqrt{K_\gamma}\Norm{\vect{r}_t},\quad
H_\gamma=G+L\max_{t<n}Q_t,\nonumber\\
T_\gamma=\sqrt{2\ell_\gamma\textstyle\sum_{t<n}V_t^G}+\tfrac43\zeta_{\max}\ell_\gamma,\quad \ell_\gamma=\log\tfrac4\gamma.
\label{s:eq-nc-prefix-row}
\end{IEEEeqnarray}

\begin{athm}[Nonconvex high-probability stationarity]
\label{s:thm-nc}
Under Assumption~\ref{s:ass-nc}, for every $\eta>0$ and $\gamma\in(0,1)$, with probability at least $1-\gamma$,
\begin{IEEEeqnarray}{c}
\frac1n\sum_{t<n}a_t\Norm{\nabla F(\vth_t)}^2\le\mathcal{U}_n(\gamma)\eqdef
\frac{2\Delta_0}{\eta n}+\frac{3}{a_*n}\sum_{t<n}(\beta_t^G)^2+\frac{L\eta}{n}\sum_{t<n}\zeta_t^2
+\frac{3L^2\eta^2\overline{\nu}^{\,2}K_\gamma}{n}\sum_{t<n}\Norm{\vect{r}_t}^2+\frac{2H_\gamma T_\gamma}{n},
\label{s:eq-nc-bound}
\end{IEEEeqnarray}
and hence
\begin{IEEEeqnarray*}{c}
\min_{t<n}\Norm{\nabla F(\vth_t)}^2\le\frac{\mathcal{U}_n(\gamma)}{a_*}.
\end{IEEEeqnarray*}
\end{athm}
The privacy term involves the row energy $\sum_t\Norm{\vect{r}_t}^2$ rather than $R$; for $\mC=\mI_n$ and constant $\zeta$ it equals $\zeta^2n(n-1)/2$, so the bound does not recover the sharp independent-noise rate.

\begin{proof}
Write $\vect{p}_t=\nabla F(\vth_t)$ and $\vect{h}_t=\check{\vg}_t=a_t\vect{p}_t+\vect{d}_t+\vect{u}_t$.

\emph{Step 1 (clipping).} As in Lemma~\ref{s:lem-clip} with $G$ in place of $LD$,
\begin{IEEEeqnarray*}{c}
\Norm{\vect{d}_t}\le\beta_t^G,\quad \E[\Norm{\vect{u}_t}^2|\set{F}_t]\le V_t^G,\quad \Norm{\vect{u}_t}\le2\zeta_t,\quad \Norm{\vect{h}_t}\le\zeta_t.
\end{IEEEeqnarray*}

\emph{Step 2 (corrected iterate).} Let $\vect{q}_t=\eta\vect{r}_t^\top\overline{\mZ}$ ($\set{F}_t$-measurable by lower-triangularity) and $\vect{y}_t=\vth_t+\vect{q}_t$. Then
\begin{IEEEeqnarray*}{c}
\vect{q}_{t+1}-\vect{q}_t=\eta\zeta_t(\mC^{-1}\overline{\mZ})[t,:]\ \Rightarrow\ \vect{y}_{t+1}=\vect{y}_t-\eta\vect{h}_t,\qquad \Norm{\nabla F(\vect{y}_t)-\vect{p}_t}\le L\Norm{\vect{q}_t}.
\end{IEEEeqnarray*}

\emph{Step 3 (descent).} By smoothness and three Young inequalities,
\begin{IEEEeqnarray*}{rCl}
F(\vect{y}_{t+1})&\le&F(\vect{y}_t)-\eta\langle\nabla F(\vect{y}_t),\vect{h}_t\rangle+\frac{L\eta^2}{2}\zeta_t^2,\\
\langle\nabla F(\vect{y}_t),a_t\vect{p}_t+\vect{d}_t\rangle&\ge&\frac12a_t\Norm{\vect{p}_t}^2-\frac32a_tL^2\Norm{\vect{q}_t}^2-\frac{3}{2a_t}(\beta_t^G)^2.
\end{IEEEeqnarray*}
Hence
\begin{IEEEeqnarray}{c}
\frac{a_t}{2}\Norm{\vect{p}_t}^2\le\frac{F(\vect{y}_t)-F(\vect{y}_{t+1})}{\eta}+\frac{3a_tL^2}{2}\Norm{\vect{q}_t}^2+\frac{3(\beta_t^G)^2}{2a_t}-\langle\nabla F(\vect{y}_t),\vect{u}_t\rangle+\frac{L\eta}{2}\zeta_t^2.
\label{s:eq-nc-pathwise-descent}
\end{IEEEeqnarray}

\emph{Step 4 (events).} Since $\vect{q}_t\sim\Gauss(\vect{0},\eta^2\overline{\nu}^{\,2}\Norm{\vect{r}_t}^2\mI_m)$,
\begin{IEEEeqnarray*}{c}
\mathcal{E}\eqdef\{\Norm{\vect{q}_t}\le Q_t\ \ \forall t<n\},\qquad \Pr(\mathcal{E})\ge1-\gamma/2.
\end{IEEEeqnarray*}
With the predictable indicator and stopped increments
\begin{IEEEeqnarray*}{c}
I_t=\boldsymbol{1}\{\Norm{\vect{q}_s}\le Q_s\ \forall s\le t\},\qquad X_t=-I_t\langle\nabla F(\vect{y}_t),\vect{u}_t\rangle,
\end{IEEEeqnarray*}
$X_t$ is a martingale difference with
\begin{IEEEeqnarray*}{c}
|X_t|\le2H_\gamma\zeta_{\max},\qquad \sum_{t<n}\E[X_t^2|\set{F}_t]\le H_\gamma^2\sum_{t<n}V_t^G,
\end{IEEEeqnarray*}
so Freedman's inequality gives $|\sum_tX_t|\le H_\gamma T_\gamma$ with probability at least $1-\gamma/2$.

\emph{Step 5.} On both events $I_t\equiv1$. Summing~\eqref{s:eq-nc-pathwise-descent} with $\vect{y}_0=\vth_0$, $F(\vect{y}_n)\ge F_{\inf}$, $a_*\le a_t\le1$, and $\Norm{\vect{q}_t}\le Q_t$ yields~\eqref{s:eq-nc-bound}.
\end{proof}

\begin{acor}[Comparison of two public schedules]
\label{s:cor-nc}
Fix $n,B,\eta,\mC,L,G,\upsilon,\alpha,\gamma$. Suppose $\min_t\zeta_t\ge2G$ for both a constant and a geometric schedule ($\rho>1$), and
\begin{IEEEeqnarray*}{c}
\sum_{t<n}\Norm{\vect{r}_t(\rho)}^2<\sum_{t<n}\Norm{\vect{r}_t(1)}^2.
\end{IEEEeqnarray*}
Then for all sufficiently large $\nu$ the geometric schedule has a strictly smaller $\mathcal{U}_n(\gamma)$.
\end{acor}
\begin{proof}
$a_*=1$ for both. In~\eqref{s:eq-nc-bound}, the row-energy term is quadratic in $\nu$ with coefficient
\begin{IEEEeqnarray*}{c}
\frac{3L^2\eta^2K_\gamma}{nB^2}\sum_{t<n}\Norm{\vect{r}_t}^2,
\end{IEEEeqnarray*}
$H_\gamma T_\gamma$ is affine in $\nu$, and the rest is $\nu$-free; the difference of the two bounds is a quadratic in $\nu$ with negative leading coefficient.
\end{proof}

\begin{aprop}[Finite-horizon envelope]
\label{s:prop-nc-envelope}
Without the gradient bound, Theorem~\ref{s:thm-nc} holds with $G$ replaced by
\begin{IEEEeqnarray*}{c}
G_\gamma\eqdef\Norm{\nabla F(\vth_0)}+L\Big(\eta\sum_{s<n}\zeta_s+\max_{t<n}Q_t\Big).
\end{IEEEeqnarray*}
\end{aprop}
\begin{proof}
Since $\vth_t=\vth_0-\eta\sum_{s<t}\vect{h}_s-\vect{q}_t$, on $\{I_t=1\}$
\begin{IEEEeqnarray*}{c}
\Norm{\vth_t-\vth_0}\le\eta\sum_{s<t}\zeta_s+Q_t\ \Rightarrow\ \Norm{\nabla F(\vth_t)}\le G_\gamma.
\end{IEEEeqnarray*}
Apply Steps 1--5 on the predictable event $I_t=1$.
\end{proof}
$G_\gamma$ grows with $n$ and $\nu$, so Proposition~\ref{s:prop-nc-envelope} cannot be combined with Corollary~\ref{s:cor-nc} while treating $G$ as $\nu$-free.


\FloatBarrier
\section{Additional Experimental Results}
\label{s:app-results}
\begin{figure}[!ht]
\centering
\begin{subfigure}[t]{0.24\textwidth}\centering\includegraphics[width=\linewidth]{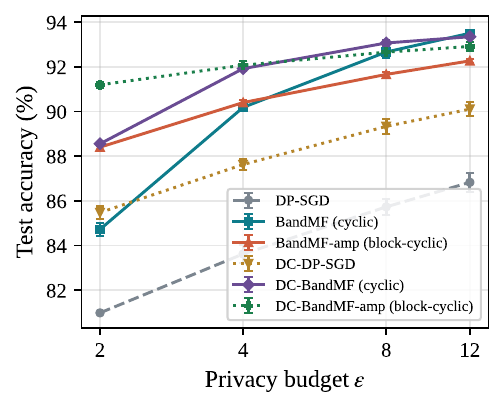}\caption{MNIST}\end{subfigure}\hfill
\begin{subfigure}[t]{0.24\textwidth}\centering\includegraphics[width=\linewidth]{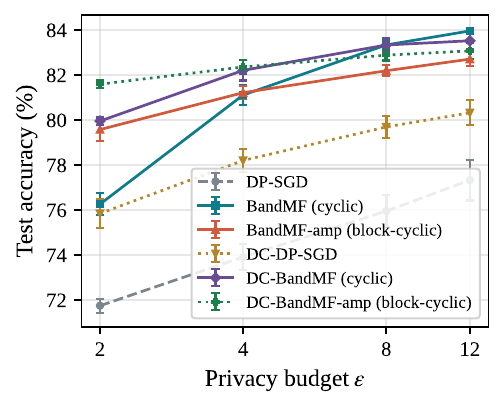}\caption{FMNIST}\end{subfigure}\hfill
\begin{subfigure}[t]{0.24\textwidth}\centering\includegraphics[width=\linewidth]{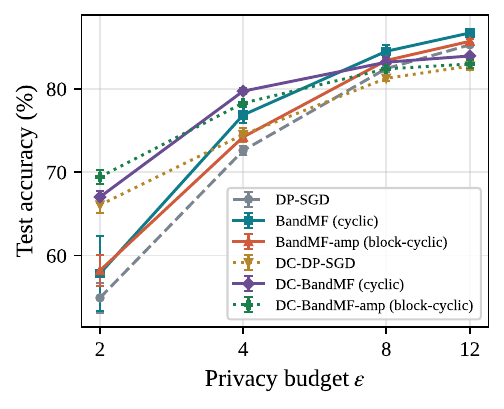}\caption{SVHN}\end{subfigure}\hfill
\begin{subfigure}[t]{0.24\textwidth}\centering\includegraphics[width=\linewidth]{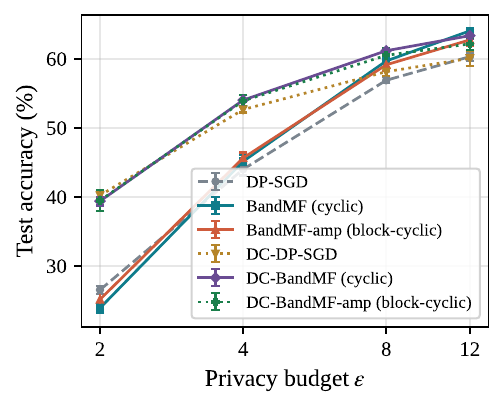}\caption{CIFAR-10}\end{subfigure}
\\[0.5ex]
\begin{subfigure}[t]{0.24\textwidth}\centering\includegraphics[width=\linewidth]{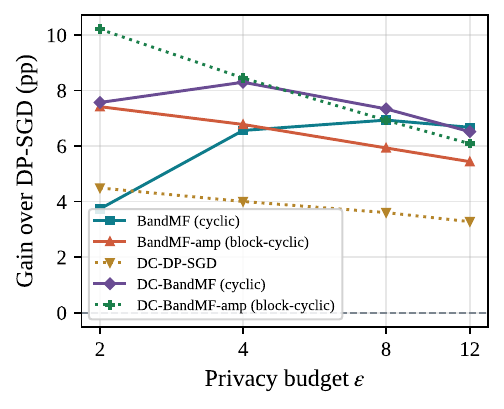}\caption{MNIST}\end{subfigure}\hfill
\begin{subfigure}[t]{0.24\textwidth}\centering\includegraphics[width=\linewidth]{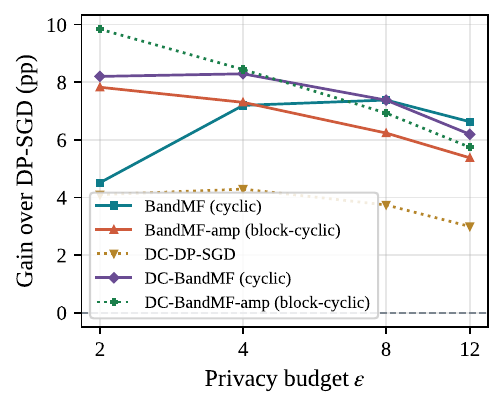}\caption{FMNIST}\end{subfigure}\hfill
\begin{subfigure}[t]{0.24\textwidth}\centering\includegraphics[width=\linewidth]{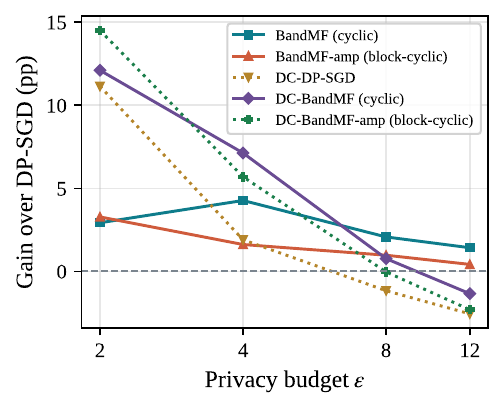}\caption{SVHN}\end{subfigure}\hfill
\begin{subfigure}[t]{0.24\textwidth}\centering\includegraphics[width=\linewidth]{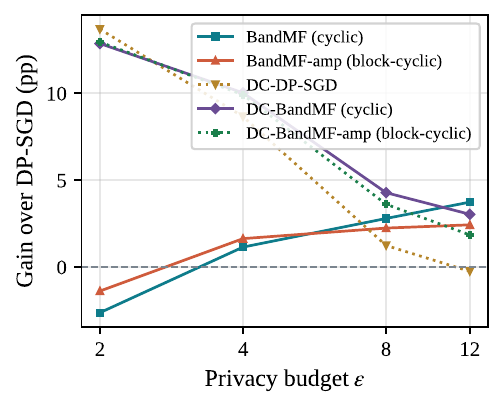}\caption{CIFAR-10}\end{subfigure}
\caption{Privacy--utility trade-off (top) and gain over DP-SGD (bottom) versus $\eps$ (mean$\pm$std over $3$ seeds).}
\label{s:fig-pu}
\end{figure}

\paragraph{All datasets.} Figure~\ref{s:fig-pu} and Table~\ref{s:tab-gains} cover all four small-scale datasets, including MNIST. FMNIST, SVHN, and CIFAR-10 gains are computed from Table~\ref{tab:main-results}.

\begin{table}[!ht]
\centering
\small
\setlength{\tabcolsep}{3.5pt}
\begin{minipage}[t]{0.49\textwidth}
\centering
\begin{tabular}{@{}llcccc@{}}
\toprule
 & Method & $\eps{=}2$ & $\eps{=}4$ & $\eps{=}8$ & $\eps{=}12$ \\
\midrule
\multirow{5}{*}{\rotatebox{90}{MNIST}} & BandMF & $+3.7$ & $+6.6$ & $+6.9$ & $+6.7$ \\
 & BandMF-amp & $+7.4$ & $+6.8$ & $+5.9$ & $+5.4$ \\
 & DC-DP-SGD & $+4.5$ & $+4.0$ & $+3.6$ & $+3.3$ \\
 & DC-BandMF & $+7.6$ & $+8.3$ & $+7.3$ & $+6.5$ \\
 & DC-BandMF-amp & $+10.2$ & $+8.5$ & $+6.9$ & $+6.1$ \\
\midrule
\multirow{5}{*}{\rotatebox{90}{FMNIST}} & BandMF & $+4.6$ & $+7.2$ & $+6.1$ & $+5.4$ \\
 & BandMF-amp & $+7.9$ & $+7.3$ & $+6.2$ & $+5.4$ \\
 & DC-DP-SGD & $+4.1$ & $+4.3$ & $+3.7$ & $+3.0$ \\
 & DC-BandMF & $+8.3$ & $+8.3$ & $+6.5$ & $+6.2$ \\
 & DC-BandMF-amp & $+9.9$ & $+8.5$ & $+6.9$ & $+6.5$ \\
\bottomrule
\end{tabular}
\end{minipage}\hfill
\begin{minipage}[t]{0.49\textwidth}
\centering
\begin{tabular}{@{}llcccc@{}}
\toprule
 & Method & $\eps{=}2$ & $\eps{=}4$ & $\eps{=}8$ & $\eps{=}12$ \\
\midrule
\multirow{5}{*}{\rotatebox{90}{SVHN}} & BandMF & $+3.0$ & $+4.3$ & $-1.9$ & $-2.6$ \\
 & BandMF-amp & $+3.3$ & $+1.6$ & $+0.4$ & $+0.4$ \\
 & DC-DP-SGD & $+11.2$ & $+1.9$ & $-1.1$ & $-2.6$ \\
 & DC-BandMF & $+12.1$ & $+7.1$ & $+0.8$ & $-1.3$ \\
 & DC-BandMF-amp & $+14.5$ & $+5.7$ & $0.0$ & $-1.0$ \\
\midrule
\multirow{5}{*}{\rotatebox{90}{CIFAR-10}} & BandMF & $-2.6$ & $+1.1$ & $+2.8$ & $+1.4$ \\
 & BandMF-amp & $-1.4$ & $+1.6$ & $+2.2$ & $+2.4$ \\
 & DC-DP-SGD & $+12.6$ & $+9.8$ & $+1.2$ & $-0.3$ \\
 & DC-BandMF & $+12.9$ & $+10.8$ & $+4.2$ & $+1.0$ \\
 & DC-BandMF-amp & $+13.0$ & $+10.7$ & $+3.6$ & $+2.5$ \\
\bottomrule
\end{tabular}
\end{minipage}
\caption{Accuracy gain over DP-SGD (\%) at equal $(\eps,\delta)$ in all $16$ settings.}
\label{s:tab-gains}
\end{table}

\paragraph{EuroSAT with a ResNet-18 and matched learning-rate decay.} Table~\ref{s:tab-eurosat} uses a GroupNorm ResNet-18~\citep{he2016deep,wu2018group} trained from scratch on EuroSAT~\citep{helber2019eurosat} with fixed $\rho_\zeta=3$ and $b=8$. DC-BandMF-amp is best at every budget; its margin over the best constant-clip baseline shrinks from $+5.6\%$ at $\epsilon=2$ to $+0.7\%$ at $\epsilon=12$, and it improves on DC-DP-SGD at every budget ($77.5\%$ vs.\ $75.2\%$ at $\epsilon=2$; $89.3\%$ vs.\ $86.8\%$ at $\epsilon=12$). Table~\ref{s:tab-lr} compares with constant clipping plus $\eta_t=\eta\cdot3^{-t/n}$ (plain SGD, separate runs). Matched decay is nearly flat in $\epsilon$ (MNIST $89.4\%\to89.5\%$; FMNIST $78.8\%\to78.8\%$) and erases the correlation gain (BandMF and DP-SGD within $0.3\%$). With correlated noise it trails DC-BandMF by $2.2$--$4.4\%$; with independent noise it is comparable to DC-DP-SGD (ahead in three of four cells, by at most $1.8\%$).

\begin{table}[!ht]
\centering
\small
\setlength{\tabcolsep}{3pt}
\begin{minipage}[t]{0.56\textwidth}
\centering
\begin{tabular}{@{}lcccc@{}}
\toprule
Method & $\eps{=}2$ & $\eps{=}4$ & $\eps{=}8$ & $\eps{=}12$ \\
\midrule
DP-SGD & 71.9$\pm$0.7 & 80.7$\pm$0.0 & 83.7$\pm$1.0 & 85.7$\pm$0.1 \\
BandMF & 66.6$\pm$1.0 & 78.8$\pm$0.8 & 85.9$\pm$0.0 & 87.5$\pm$0.2 \\
BandMF-amp & 70.0$\pm$0.5 & 82.8$\pm$0.6 & 86.6$\pm$0.3 & 88.6$\pm$0.0 \\
DC-DP-SGD & 75.2$\pm$0.2 & 82.9$\pm$0.4 & 85.7$\pm$0.4 & 86.8$\pm$0.6 \\
DC-BandMF & 73.0$\pm$0.6 & 82.4$\pm$0.2 & 85.9$\pm$0.6 & 89.1$\pm$0.1 \\
DC-BandMF-amp & \textbf{77.5$\pm$1.2} & \textbf{84.1$\pm$0.7} & \textbf{87.4$\pm$0.6} & \textbf{89.3$\pm$0.1} \\
\bottomrule
\end{tabular}
\captionof{table}{EuroSAT, GroupNorm ResNet-18 ($B=512$, $n=2{,}100$, $k=50$; $2$ seeds; $\delta=10^{-5}$).}
\label{s:tab-eurosat}
\end{minipage}\hfill
\begin{minipage}[t]{0.42\textwidth}
\centering
\begin{tabular}{@{}lcccc@{}}
\toprule
 & \multicolumn{2}{c}{MNIST} & \multicolumn{2}{c}{FMNIST} \\
\cmidrule(lr){2-3}\cmidrule(lr){4-5}
Method & $\eps{=}4$ & $\eps{=}8$ & $\eps{=}4$ & $\eps{=}8$ \\
\midrule
DP-SGD & 83.6 & 85.7 & 73.8 & 75.9 \\
\ \ + LR decay & 89.4 & 89.5 & 78.8 & 78.8 \\
DC-DP-SGD & 87.6 & 89.3 & 78.2 & 79.7 \\
BandMF & 90.2 & 92.6 & 81.1 & \textbf{83.4} \\
\ \ + LR decay & 89.7 & 89.8 & 78.7 & 78.9 \\
DC-BandMF & \textbf{91.9} & \textbf{93.1} & \textbf{82.2} & 83.3 \\
\bottomrule
\end{tabular}
\captionof{table}{Matched learning-rate decay ($\eta_t\propto\zeta_t$, $\rho=3$; mean of $3$ seeds, std $\le0.8$).}
\label{s:tab-lr}
\end{minipage}
\end{table}

\paragraph{Untuned decay rate.} Rerunning with a single a-priori $\rho_\zeta=3$ preserves every claim: a DC variant still wins all $\epsilon\in\{2,4\}$ settings (FMNIST $\epsilon=2$: $81.6\%$ vs.\ $79.6\%$; SVHN $\epsilon=2$: $69.4\%$ vs.\ $58.2\%$; CIFAR-10 $\epsilon=2$: $40.2\%$ vs.\ $26.5\%$; CIFAR-10 $\epsilon=4$: $54.0\%$ vs.\ $45.6\%$), so the reported gains are not an artifact of tuning $\rho_\zeta$.

\end{document}